\pdfoutput=1 %
\documentclass[manuscript,screen,nonacm]{acmart} %
\AtBeginDocument{%
  }

\setcopyright{acmlicensed}
\copyrightyear{2018}
\acmYear{2018}
\acmDOI{XXXXXXX.XXXXXXX}
\acmConference[Conference acronym 'XX]{Make sure to enter the correct
  conference title from your rights confirmation email}{June 03--05,
  2018}{Woodstock, NY}
\acmISBN{978-1-4503-XXXX-X/2018/06}

\usepackage{variables} 
\renewcommand{\received}[2][]{} %
\begin{document}

\title{Compensating for Time Delay in Risk-Sensitive Teleoperation}

\author{Mason O. Smith}
\email{mosmith3@asu.edu}
\affiliation{%
  \institution{Arizona State University}
  \city{Mesa}
  \state{Arizona}
  \country{USA}
}

\author{Ash Srivastava}
\orcid{0009-0003-2772-7787}
\affiliation{%
  \institution{Arizona State University}
  \city{Mesa}
  \state{Arizona}
  \country{USA}
}
\email{asriv132@asu.edu}

\author{Chinmay Amrutkar}
\affiliation{%
  \institution{Arizona State University}
  \city{Mesa}
  \state{Arizona}
  \country{USA}
}
\email{camrutka@asu.edu}

\author{Wenlong Zhang}
\affiliation{%
  \institution{Arizona State University}
  \city{Mesa}
  \state{Arizona}
  \country{USA}
}
\email{wenlong.zhang@asu.edu}

\renewcommand{\shortauthors}{Smith et al.}

\begin{abstract}
    Teleoperated robots are subject to bidirectional network delay: the operator's downlink observations and uplink commands reach their destinations late. This work posits that operators compensate for the downlink delay by forming an uncertain belief about the undelayed state and choosing a risk-sensitive action for that state. The robot must then compensate for the uplink delay by using a human model to predict the operator's undelayed action. Because the state is uncertain, every operator action is a decision under risk. Human models that assume a (noisy-)rational operator or require substantial prior data do not account for the operator's risk preferences, which can lead to robot execution that is misaligned with the operator. This paper extends Risk-Sensitive Theory of Mind (RS-ToM) to continuous state and action spaces and uses it to compensate for the uplink delay in line with the operator's risk preferences. A finite set of Soft Actor-Critic policies, each conditioned on a point in a space of Cumulative Prospect Theory parameters, is mixed at runtime to predict actions across a continuous spectrum of risk-sensitive behavior, and a confidence-gated shared control strategy fuses this prediction with the delayed command. Simulated experiments show that Bayesian linear regression (Bayes-LR) is the most accurate approach to mixing the policies. In a between-subjects study, $N=14$ participants teleoperated a TurtleBot~4 while either an RS-ToM or a risk-neutral partner compensated for the delay. Compared with the risk-neutral partner, the RS-ToM partner agreed more closely with operator commands, was perceived as more aligned with their risk preferences, was viewed as more trustworthy, and built trust over time, without degrading task performance.
\end{abstract}



\received{TBD}
\received[revised]{TBD}
\received[accepted]{TBD}

\maketitle

\section{Introduction}\label{ch5:sec:introduction}
Teleoperation keeps a human operator in the loop when a robot must act in settings where full autonomy is not yet feasible and the task must rely on human dexterity or decision-making, such as space exploration \cite{sheridan1993space}, urban search and rescue \cite{scholtz2004evaluation,murphy2004human}, and nuclear decommissioning \cite{pulgarin2025traditional}. In each case, the operator commands the robot over a network that delays both the observations sent to the operator and the commands sent to the robot \cite{sheridan1993space}. Even sub-second delays degrade performance and safety in mobile-robot navigation \cite{chen2007human,vozar2018development,storms2017shared}. Delayed observations leave the operator uncertain about where the robot is now, while delayed commands arrive after the state they were chosen for has passed.

The first problem falls on the operator. Operators cope by moving and waiting \cite{ferrell1965remote} or by using internal models to predict the robot's current state from delayed feedback and their recent commands \cite{miall1993cerebellum}, although this compensation is only partial \cite{foulkes2000adaptation,miall2006adaptation}. Because the robot's dynamics are also uncertain, this prediction is a distribution over possible current states rather than a single state. Choosing a command is therefore a decision under risk, which people make with an individual risk-sensitivity that deviates from \ac{EUT} and is commonly described by \ac{CPT} \cite{wu2009economic,nagengast2010risk,tversky1992advances}. In driving, for example, perceived risk shapes the speed and lateral position that drivers choose \cite{kolekar2020human,kolekar2021risk}. Thus, we view an operator not as a single risk-neutral policy, nor as one of a few discrete types, but as a point on a continuous spectrum of risk-sensitive behaviors that differs between operators \cite{kahneman2013prospect}.

In our formulation, the operator compensates for the observation delay but not for the delay on their own commands (Sec.~\ref{ch5:sec:formulation}). The robot is well placed to address this residual delay, since it knows both the delay and its own state. Among robot-side approaches \cite{farajiparvar2020brief}, model-mediated teleoperation lets the robot act on a local model of the remote environment \cite{mitra2008model}. Here, a robot can compensate for the downlink delay (i.e., on observations) by showing the operator a predicted current state \cite{bejczy1990phantom,reddy2021assisted}, or for the uplink delay (i.e., on commands) by predicting the operator's current command and acting on it \cite{lu2024dynamic,nikpour2021adaptive}. The present work addresses the uplink delay. However, existing uplink compensation either learns under a (noisy-)rational operator model or requires substantial prior data to clone the operator's behavior \cite{pomerleau1991efficient}, which may be costly or infeasible to collect when the task is risky. Thus, these approaches do not account for the operator's risk preferences when acting on \ctrack{1}{their} behalf.

The cost of this gap is not only prediction error. For example, if a robot compensates for delay by acting as a risk-seeking operator would, it is likely to pass closer to an obstacle than a cautious (i.e., risk-averse) operator would choose. This misalignment bears directly on trust, which is only meaningful when the truster is vulnerable (i.e., when risk is present) \cite{stuck2022importance} and which rests on how a partner behaves (i.e., its process) as well as on its outcomes (i.e., its performance) \cite{lee2004trust}. Thus, a partner that compensates with the operator's own risk attitude may earn trust even when task outcomes do not change.

Our prior work introduced \ac{RSTOM} to model this kind of risk-sensitivity. An \ac{RSTOM} endows a robot with a model of a partner whose risk preferences may differ from \ctrack{1}{the robot's} own (rational) preferences \cite{devin2016implemented}. This model is built from candidate policies with different \ac{CPT} parameters. These behaviors are cognitively valid (i.e., each parameter maps to a documented bias), the model is data-free (i.e., it needs no human data to build), and alignment is zero-shot (i.e., it needs no data from the operator before the interaction). The theory of \ac{RSTOM}, together with the deep learning methods that make it tractable in complex teaming tasks, was established in \cite{smith2025risk}.
With human partners, we found that alignment matters and that trust decreases when the robot makes the wrong risk-sensitive inference \cite{smith2025wrong}. Relative to traditional assumptions of noisy-rationality, we also found that an \ac{RSTOM} did not degrade overall performance while improving trust, albeit heterogeneously, with risk-averse participants benefiting more \cite{smith2026beyond}.
While these studies are a good step towards risk-aligned teaming, they operate in discrete state and action spaces and match the human to a single candidate policy. Teleoperation instead requires continuous control in real time, and an operator need not match any single candidate.

Motivated by this gap, this paper investigates whether \ac{RSTOM} can compensate for the delay on an operator's commands in a way that aligns with their risk preferences. To do so, we extend \ac{RSTOM} to continuous state and action spaces. A risk-sensitive variant of \ac{SAC} (\ac{CPT}-\ac{SAC}) learns over the belief about the current robot state that delay and uncertain dynamics create, and a grid of \ac{CPT} parameters yields a population of policies that spans the spectrum of operator behavior (Sec.~\ref{ch5:sec:learning}). The robot then places the operator within this population online and predicts the command that the operator is giving now (Sec.~\ref{ch5:sec:inference}). Finally, a shared control approach fuses this prediction with the delayed command (Fig.~\ref{ch5:fig:delay-system}), arbitrating by a confidence \cite{storms2017shared,dragan2013policy} that is set by the prediction's recent error. Thus, the robot compensates more when it is aligned with the operator and less when it is not, since misaligned compensation would likely degrade trust \cite{smith2025wrong} (Sec.~\ref{ch5:sec:action-fusion}).

We evaluate this partner in two stages. First, simulated experiments select the inference algorithm by comparing it with learned forward models under the 100~ms real-time limit (Sec.~\ref{ch5:sec:simulated-experiments}). We then compare the \ac{RSTOM} partner with an \ac{EUT} partner in a between-subjects study in which 14 participants teleoperated a TurtleBot~4 (Sec.~\ref{ch5:sec:human-experiments}). The \ac{RSTOM} partner agreed more closely with the operators' commands, was perceived as more aligned with their risk-taking, and earned higher overall trust that grew over trials, while task performance did not change significantly.
Thus, these results suggest that aligning compensation with the operator's risk attitude is primarily a process-level route to trust \ctrack{1}{rather than} a performance-level route \ctrack{1}{through} better task outcomes.

In summary, this paper makes the following contributions:
\begin{itemize}
    \item An extension of \ac{RSTOM} to continuous, delayed teleoperation, in which \ac{CPT}-\ac{SAC} learns over a belief \ctrack{1}{about} the current robot state to produce a population of risk-sensitive policies (Secs.~\ref{ch5:sec:formulation} and~\ref{ch5:sec:learning}).
    \item Online risk-sensitive action inference that places an operator within this continuous population space and predicts their current command in real time (Sec.~\ref{ch5:sec:inference}). Several approaches to achieving this are evaluated in simulated experiments where we found Bayesian linear regression (Bayes-LR) to best predict actions from an arbitrary mix of expert candidates (Sec.~\ref{ch5:sec:simulated-experiments}).
    \item Delay compensation through confidence-gated shared control that assists in proportion to how well the robot is aligned with the operator (Sec.~\ref{ch5:sec:action-fusion}).
    \item A human study ($N=14$) in which an \ac{RSTOM} partner improved action agreement, subjective risk alignment, and trust over an \ac{EUT} partner without a significant change in performance, with a behavioral risk measure that captured driving risk better than self-report (Secs.~\ref{ch5:sec:human-methods} and~\ref{ch5:sec:human-experiments}).
\end{itemize}

\ctrack{1}{Section}~\ref{ch5:sec:related-work} reviews related work. \ctrack{1}{Section}~\ref{ch5:sec:formulation} formulates the delayed teleoperation problem, and Sec.~\ref{ch5:sec:pipeline} presents the delay-compensation pipeline. \ctrack{1}{Section}~\ref{ch5:sec:methods} describes the experiments, whose results are reported in Secs.~\ref{ch5:sec:simulated-experiments} and~\ref{ch5:sec:human-experiments}. \ctrack{1}{Section}~\ref{ch5:sec:discussion} discusses the findings and limitations, and Sec.~\ref{ch5:sec:conclusion} concludes.

\section{Related Work}\label{ch5:sec:related-work}
This section covers teleoperation under delay, human decisions under risk, risk in robot planning and learning, models of risk-sensitive partners, and the link between trust, risk, and alignment.

\paragraph{Teleoperation Under Time Delay}\label{ch5:sec:rw-delay}
Network delay affects both the observations sent to the operator and the commands sent to the robot, and the operator perceives only the combined round-trip lag \cite{sheridan1963remote,ferrell1965remote,sheridan1993space}. 
Even sub-second delays degrade performance and safety in mobile-robot navigation \cite{chen2007human,vozar2018development,storms2017shared}. 
Here, operators can cope by deploying a stop-and-wait strategy \ie{moving and then waiting for feedback} \cite{ferrell1965remote} or by predicting the current state from delayed feedback and recent commands with internal forward models \cite{miall1993cerebellum,wolpert1995internal,kording2004bayesian}. 

However, the latter operator-side strategy only compensates for part of the delay.
In manual tracking tasks, practice with delayed visual feedback reduces error, but control does not return to its undelayed form \cite{miall2006adaptation}. This suggests that learned prediction only partly compensates for the delay \cite{foulkes2000adaptation}, and that compensation is best described by a predictive feedforward model rather than a Smith predictor\footnote{A Smith predictor is an internal model that simulates the plant and the delay, so the controller can act as if there \ctrack{1}{were} no delay and feedback were immediate \cite{smith1957closer}.} \cite{miall2006adaptation}. 

We then posit that it should be the robot's job to compensate for the remaining delay, specifically in a way that matches the operator's risk preferences.
Traditional robot-side time-delay compensation approaches fall into one of three categories \cite{farajiparvar2020brief}:
    i) supervisory control settings where the operator issues higher-level commands while the robot closes the loop locally \cite{sheridan1992telerobotics},
    ii) predictive control approaches that estimate future states to keep the system responsive and transparent \cite{uddin2016predictive}, and
    iii) passivity-based control that prioritizes system stability over state transparency \cite{desoer2009feedback, nuno2011passivity}.

Our work aligns with the predictive control approach where we focus on model-mediated teleoperation, which lets an agent act on a local model of the remote environment \cite{mitra2008model}.
In this setting, a robot can help compensate for the operator's
    downlink (observations sent to the operator from the robot) 
    or uplink (\ctrack{1}{commands} sent to the robot from the \ctrack{1}{operator}) delay.
    
Compensating \ctrack{1}{for} downlink delay 
    entails providing the operator with a local model of the undelayed robot state. 
    Most commonly, this is done by propagating a system dynamics model and communicating the robot's state via 
        predictive displays \cite{bejczy1990phantom, reddy2021assisted} 
        or haptic feedback \cite{hokayem2006bilateral}.      
Compensating for operator uplink delay
    \ctrack{1}{entails} providing the robot with a local prediction of the operator's undelayed action.
    This is done by propagating a predictive model of operator behavior forward in time proportional to the network delay, thus offsetting \ctrack{1}{it}.
    Similar to our work, the operator model has been defined using methods like dynamic movement primitives \cite{lu2024dynamic} and neural networks \cite{nikpour2021adaptive}.
    Because learning an operator model is a behavioral cloning problem \cite{pomerleau1991efficient}, many other architectures also apply, including mixtures of experts \cite{jacobs1991adaptive}, variational autoencoders \cite{kingma2014auto}, transformers \cite{vaswani2017attention}, and behavior transformers \cite{shafiullah2022behavior,lee2024behavior}.

However, traditional approaches to uplink delay compensation either \ctrack{1}{learn} under a (noisy-)rational \ctrack{1}{operator} model or \ctrack{1}{require} substantial prior interaction data, which may be expensive or infeasible to collect when risk is present.
Thus, \ctrack{1}{a gap remains for data-free, risk-sensitive alignment} in this setting.
This gap also motivates an alignment-moderated arbitration strategy for shared control. 
Arbitration in shared control refers to blending operator and robot commands according to some measure of confidence \cite{storms2017shared, dragan2013policy}. 
Because the robot's goal is to align with the operator's risk preferences while it compensates for the uplink delay, we use the recent error of the operator model (Sec.~\ref{ch5:sec:action-fusion}) to estimate its confidence in modeling the operator's risk attitude.
This confidence is then used to moderate the tradeoff between delay compensation and possible misalignment \ctrack{1}{after compensation}.
As a result, the robot compensates more for the delay when it is aligned with the operator and less when it is not, in order to preserve trust.

\paragraph{Human Decision-Making Under Risk}\label{ch5:sec:rw-risk}
Predicting an operator requires a model of how they decide. Humans are commonly modeled as Boltzmann-rational decision-makers who choose actions in proportion to the exponential of their expected utility \cite{briggs2023normative,vonneumann1944theory}. This model rests on assumptions, such as stochastic dominance, that risky and uncertain decisions often violate \cite{kahneman1974judgment}. \ac{CPT} is one of the most widely used descriptions of these violations \cite{tversky1992advances}: outcomes are subject to framing effects \cite{tversky1981framing} and loss aversion \cite{kahneman2013prospect}, and probabilities to certainty and pseudo-certainty effects \cite{kahneman2013prospect}. A risk-seeking (i.e., optimistic) person overweights favorable outcomes and underweights unfavorable ones, as is common when a decision is framed as seeking a gain \cite{osullivan2015neural}. A risk-averse (i.e., pessimistic) person does the reverse, as is common when a decision is framed as avoiding a loss \cite{mansour2006there}. Both attitudes vary between individuals and contexts \cite{kahneman2013prospect}.

Risk-sensitivity extends beyond economic choices. Sensorimotor decisions are risk-sensitive and distort probabilities \cite{wu2009economic,nagengast2010risk,braun2011risk}. In driving, the everyday task closest to ours, perceived risk is linked to the speed and lateral position that drivers choose, both in a driver model \cite{kolekar2020human} and on a test track \cite{kolekar2021risk}. Speed and clearance to obstacles are therefore a natural behavioral signature of risk attitude when teleoperating a mobile robot.

Measuring that attitude is harder. Individual \ac{CPT} parameters are recovered from choices with low confidence \cite{walasek2021you}. Self-report scales such as the \ac{RPS} are reliable \cite{meertens2008measuring}, but risk taking is domain-specific \cite{weber2002domain}, and self-reported risk propensity correlates only weakly with behavioral measures of risk \cite{frey2017risk}. We therefore measure risk behaviorally within the task and report how this measure relates to self-report (Sec.~\ref{ch5:sec:rs-results}).

\paragraph{Risk and Uncertainty in Robot Planning and Learning}\label{ch5:sec:rw-robot-risk}
In robotics, \ac{CPT} appears both as an objective for the robot's own behavior and as a model of the human. The terms for robots that handle risk are often used interchangeably, so we separate risk-aware, risk-sensitive, and uncertainty-aware robots from the \ac{RSTOM} used here.

A risk-aware robot bounds the risk that it is exposed to, typically with measures such as Conditional Value at Risk (CVaR) that can only express risk-aversion \cite{hakobyan2019risk,tan2022survey}. A risk-sensitive robot applies more general measures such as \ac{CPT}, which can also express risk-seeking, within policy optimization \cite{jie2018stochastic,prashanth2016cumulative} or temporal-difference learning \cite{danis2023multi,ramasubramanian2021reinforcement}. An uncertainty-aware robot handles uncertainty rationally, including uncertainty in its model of the human. It plans for uncertain outcomes \cite{kahn2017uncertainty}, gathers information \cite{hsu2020pomdp}, or explores \cite{liu2020human} so that the modeled human feature is better observed, or plans to avoid future uncertainty in the human model \cite{favier2023models}. All three keep a rational model of the human. An \ac{RSTOM} changes the model itself to describe the human's risk-sensitivity.

Delay adds its own uncertainty. A decision problem with constant observation or action delays reduces to an undelayed one on a state augmented with the pending actions \cite{katsikopoulos2003markov}, and when the dynamics are nearly deterministic, a planner can approximate the current state by simulating those actions forward from the last observation \cite{walsh2009learning}. Both roll forward to a single most likely state. Our policies roll the delayed state forward under many sampled dynamics models (Sec.~\ref{ch5:sec:setup}), so delay yields a distribution over current states for a \ac{CPT} value to weigh. Existing value-based \ac{CPT} methods are tabular (e.g., value iteration \cite{ferreira2021risk,kwon2020humans}, Q-learning \cite{danis2023multi}, and SARSA \cite{ramasubramanian2021reinforcement}), which confines them to low-dimensional problems. The \ac{CPT}-\ac{SAC} algorithm of Sec.~\ref{ch5:sec:learning} learns in continuous state and action spaces over the belief that delay and uncertain dynamics create.

\paragraph{Modeling Risk-Sensitive Partners}\label{ch5:sec:rw-partners}
In the present work, a robotic \ac{ToM} refers to a robot holding a descriptive model of a human partner whose preferences may differ from the robot's own \cite{devin2016implemented}. We \ctrack{1}{use this concept} to frame collaboration as a value alignment problem \cite{yuan2022situ}.
Computationally, this type of \ac{ToM} infers and matches a partner's hidden properties from observable behavior through a mechanism called inverse planning \cite{tabrez2020survey}.
This requires a model of human planning that is obtained \ctrack{1}{either by} prescribing (rational) choice rules that afford policy composition \cite{jaraettinger2019theory} or by directly learning policies from prior data \cite{rabinowitz2018machine}.
When prior data are not available, the prescribed choice rule matters where failing to consider how humans actually behave can damage coordination \cite{carroll2019utility}. In the context of the present paper, we consider how human risk-sensitivity moderates coordination without the need for prior interaction data.

\ctrack{1}{Specifically, we use} \ac{RSRL} to generate candidate policies representing varying human behavior. 
Existing works apply several alternative \ctrack{1}{risk measures} within \ac{RSRL} such as CVaR and exponential utility. For a survey of these risk measures in \ac{RSRL}, we refer the reader to \cite{ghaemi2024risk}. 
In particular, \ac{CPT}-RL methods \cite{danis2023multi, smith2025risk, kwon2020humans, smith2025wrong, jie2018stochastic, prashanth2016cumulative} \ctrack{1}{have} received growing attention \ctrack{1}{because of the cognitive validity and the range of behaviors that they afford}. 
Closest in learning formulation, \ac{CPT} with Nash Q-learning generated risk-sensitive joint strategies in a grid-world navigation task \cite{danis2023multi}.
However, complex domains require deep learning to be tractable, and \ac{CPT}-based methods exist for deep Q-learning \cite{smith2025risk, rajabi2022privacy}, actor-critic \cite{ramasubramanian2021reinforcement}, proximal policy optimization \cite{didkivskyi2024using, markowitz2021deep}, and policy-gradient algorithms \cite{jie2018stochastic, prashanth2016cumulative}.
Generally, these works focus on generating \ctrack{1}{``human-like''} behaviors by using the median \ac{CPT} parameter estimates of \cite{tversky1992advances}, which describe risk-averse behavior, and so emulate a single, fixed mode of risk-sensitivity. While these works are a step in the right direction, humans vary widely between individuals and contexts while learned coordination strategies change sharply with the \ac{CPT} parameterization \cite{ferreira2021risk}. This implies that a fixed mode of bias may be as insufficient for modeling human behavior as assuming \ctrack{1}{that humans} are rational. 
Our prior work addressed this gap with an \ac{RSTOM} that reasons over several modes of risk-sensitivity in discrete coordination settings \cite{smith2025wrong,smith2025risk,smith2026beyond}. To our knowledge, few other works formulate a \ac{ToM} over human risk-sensitivity with \ac{CPT}.

\paragraph{Trust and Risk}\label{ch5:sec:rw-trust}
Trust is a precondition for effective human-autonomy teaming \cite{lee1992trust,david2016defense} and shapes attitudes toward, acceptance of, and reliance on automation \cite{ghazizadeh2012extending}. People calibrate trust toward the system's trustworthiness, and poor calibration leads to misuse or disuse \cite{lee2004trust}. 
Trustworthiness is commonly described by ability, integrity, and benevolence \cite{mayer1995integrative}, which \cite{lee2004trust} recast as the purpose, process, and performance of the automation, of which only the last two are observed during interaction.
Trust is commonly modeled as a latent state that evolves as partners interact. 
The dynamics of trust have been studied in \cite{guo2021modeling, yang2022trust}, which found three properties:
        \textit{continuity}, referring to dependence on the prior trust state;
        \textit{negativity}, whereby failures depress trust more than successes elevate it;
        and \textit{stabilization} of trust over repeated interaction.
We \ctrack{1}{use} the negativity and stabilization properties in our later analysis of trust.
While \cite{guo2021modeling, yang2022trust} used only performance-level trust constructs, our later analysis also investigates the effects of process-level constructs \cite{lee2004trust}, because we suspect an inverse relationship between performance and process perceptions when the robot aligns with suboptimal policies.

Trust is only meaningful when the truster is vulnerable to \ctrack{1}{the} consequences of autonomy actions, and without this risk it simply reduces to confidence in the system \cite{stuck2022importance,li2019no}. Thus, a truster, by definition, will always be afforded the opportunity to be risk-sensitive. This risk-trust connection is the primary reason why risk-sensitivity, and not other forms of bias, \ctrack{1}{was} studied in the current line of work. 
The trust-risk relationship is \ctrack{1}{strong} enough that \cite{stuck2022importance} formulated an enhanced trust calibration model that defines perceived relational risk, perceived situational risk, and risk-taking propensity mechanisms within the trust calibration model. Here, we see that higher perceived relational \cite{stuck2022importance} and situational \cite{li2019no} risk prompt lower trust. The individual's own risk-taking propensity, the subject of modeling in \ac{RSTOM}, also moderates trust \cite{hoff2015trust}.
People who have lower risk-taking propensity \ie{more risk-averse} tend to trust automation more overall \cite{ferronato2020does,cummings2010supporting}. As a consequence, the later study investigates how risk-sensitivity moderates trust and trust dynamics.

\section{Problem Formulation}\label{ch5:sec:formulation}
\begin{figure}[h]
            \includegraphics[width=\linewidth]{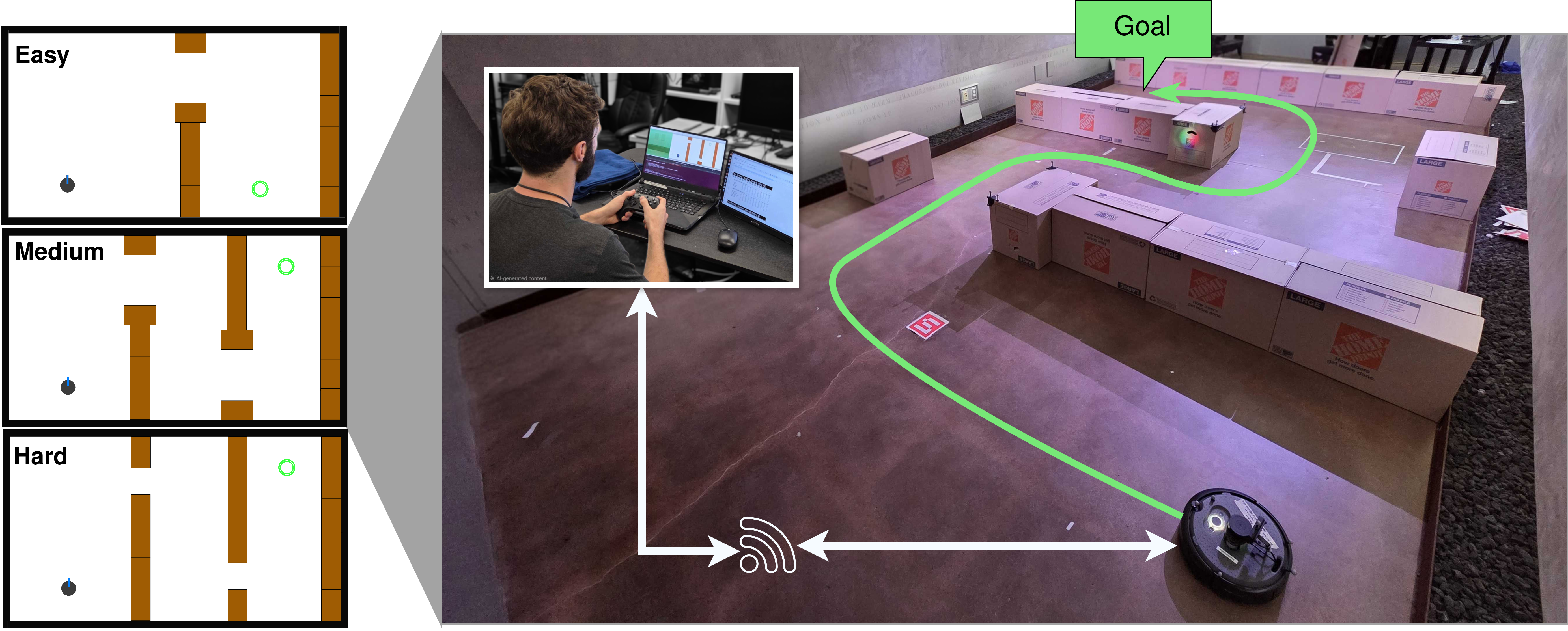}
            \caption[Teleoperation Testbed]{Illustration of the teleoperation testbed using the TurtleBot~4 robot. The operator is seated in front of a monitor and provided with a game controller, both of which are connected to a remote robot over a network with induced delay. The robot navigates one of three (easy, medium, and hard) layouts while the operator receives delayed video feedback. When the operator completes the task, their screen flashes green.}
            \Description{Illustration of the teleoperation testbed using the TurtleBot 4 robot. The operator is seated in front of a monitor and provided with a game controller, both of which are connected to a remote robot over a network with induced delay. The robot navigates one of three (easy, medium, and hard) layouts while the operator receives delayed video feedback. When the operator completes the task, their screen flashes green.}
            \label{ch5:fig:hardware-setup}
        \end{figure}

\begin{figure}[t]
             \centering
             \includegraphics[width=1\linewidth]{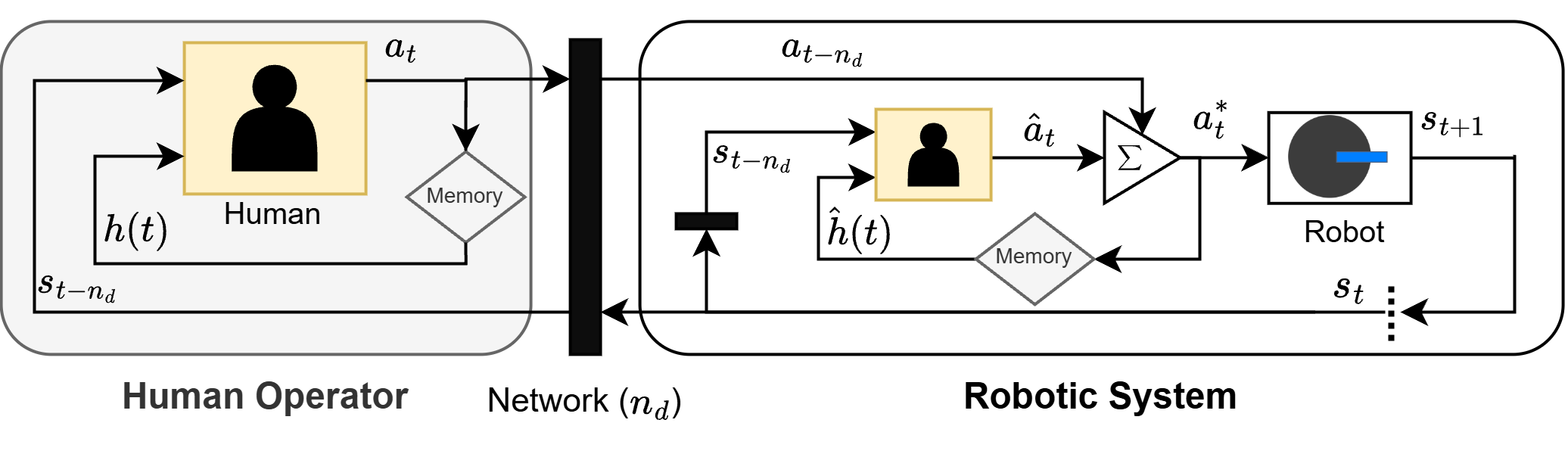}
             \caption[Delayed Teleoperation System Diagram]{Delayed Teleoperation System Diagram. The human operator has access to a delayed state $s_{t-\ndelay}$ and their action history $\ahist_{t}$. The yellow block then represents the human mode, in which the human reconstructs a belief about the \ctrack{1}{undelayed} state $s_t$ and \ctrack{1}{makes} a risk-sensitive decision that emits action $a_t$. The robot emulates this human system on its side of the network to predict \ctrack{1}{the undelayed} action $\hat{a}_t$ and fuses ($\Sigma$) it with the true, delayed human action $a_{t-\delayticks}$ according to the arbitration scheme in Sec.~\ref{ch5:sec:action-fusion}. The fused action $a^*_t$ is then executed on the robot system where the true state progresses to $s_{t+1}$. The robot then recovers the appropriate delayed state $s_{t-\ndelay}$ and action history $\infer{\ahist}_t$ that stores $a^*_t$.}
             \Description{Delayed Teleoperation System Diagram showing how the robot and human received delayed signals from each other. Covers how the human model reconstructs a belief about the undelayed state and make a risk-sensitive decision that emits action. The robot emulates this human system on its side of the network to predict undelayed action locally. Delayed and predicted actions are then fused based on how accurate previous predictions were.}
             \label{ch5:fig:delay-system}
         \end{figure}

This section describes how \ac{RSTOM} is extended to continuous state and action spaces and deployed as a delay-compensation partner for a human teleoperator. We first introduce the risky teleoperation task and testbed (Fig.~\ref{ch5:fig:hardware-setup}). We then state the modeling assumptions about the human operator and define the robot's goal of compensating for delay on the human's commands (Fig.~\ref{ch5:fig:delay-system}). Next, the \ctrack{1}{delay-compensation} pipeline is presented in four parts: i) the delayed decision problem and the belief over robot dynamics from which a distribution over current states is reconstructed (Sec.~\ref{ch5:sec:setup}), ii) the risk-sensitive \ac{SAC} learner and the resulting population of \ctrack{1}{\ac{CPT}} policies, which act as synthetic humans (Sec.~\ref{ch5:sec:learning}), iii) the inference step, which predicts the operator's current command online as a weighted mixture of these policies (Sec.~\ref{ch5:sec:inference}), and iv) the shared-control scheme that fuses this prediction with the delayed human command (Sec.~\ref{ch5:sec:action-fusion}). Finally, we describe the analysis, which has two parts. Simulated experiments select the inference algorithm. Human experiments then evaluate \ctrack{1}{the risk alignment and trust of a partner that uses this algorithm} against an \ac{EUT} baseline, under the hypotheses stated in Sec~\ref{ch5:sec:hypothesis}

\begin{figure}[h]
        \centering
        \includegraphics[width=0.99\linewidth]{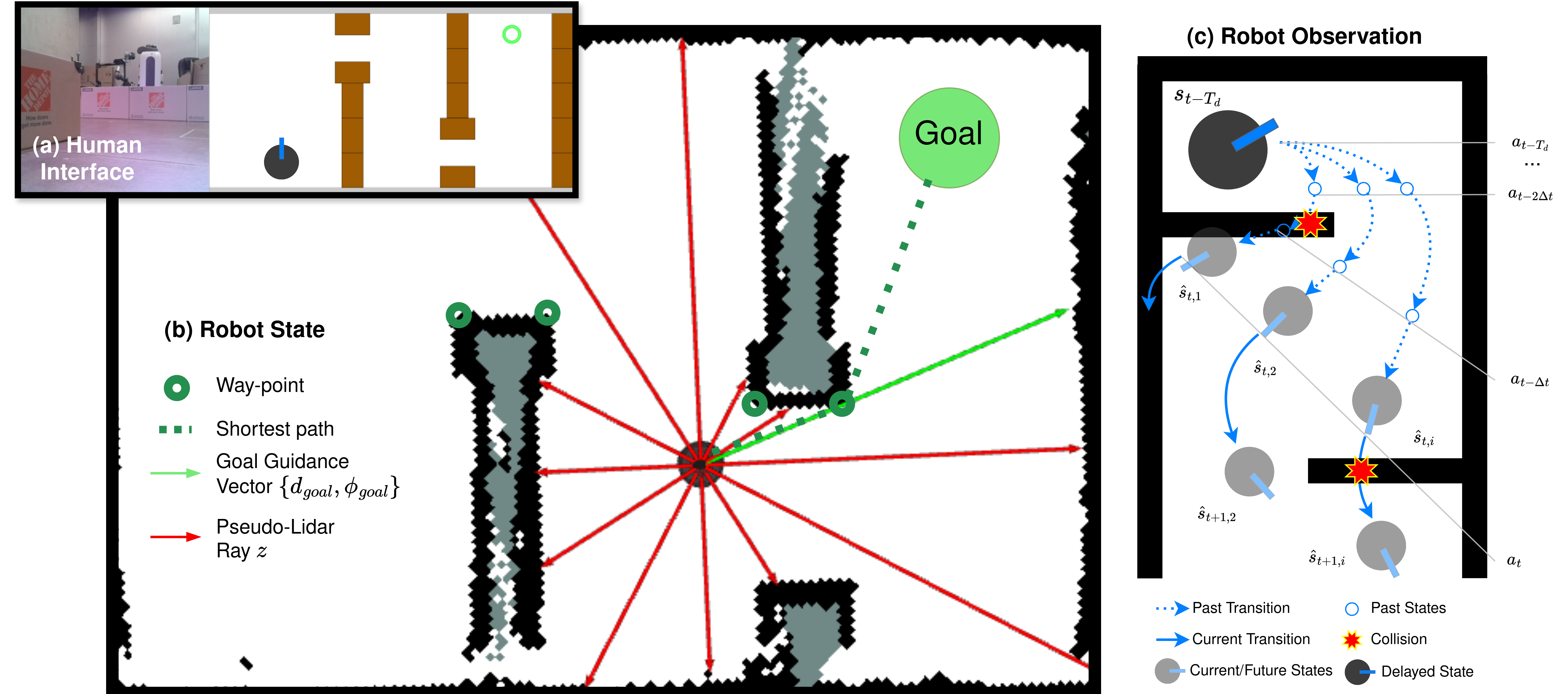}
        \caption[Teleoperation State and Observation Space]{Illustration of state and observation space. In (a), the human observes a delayed camera feed and a static map of the layout. In (b), the human's situational awareness and path planning \ctrack{1}{are} emulated using the pseudo-lidar rays $\lidar_{1..12}$ and goal guidance vector $\{\distgoal, \anggoal\}$, respectively. This image shows state reconstruction on hardware, where $\lidar_{1..12}$ are reconstructed from ray intersections with the \ac{SLAM} map while $\{\distgoal, \anggoal\}$ is computed from the shortest-path route to the goal retrieved from manually placed motion capture waypoints. The illustration in (c) shows how the robot observation $\obs_t$ is the delayed state augmented with a history of actions in a way that can recover a distribution over possible current states given uncertain robot dynamics. }
        \Description{Three-part illustration of the task state. Part (a), at the top left, shows the human interface: a delayed camera image from the robot next to a top-down map of the layout with the obstacles, the robot and the goal. Part (b) shows the robot on an occupancy map built by SLAM, with twelve red pseudo-lidar rays from the robot to the surrounding obstacles, green way-points at the obstacle corners, a dotted green shortest path to the goal, and a green goal-guidance vector that gives the distance and bearing to the goal. Part (c), on the right, shows the delayed robot position rolled forward through the recent commands along several possible branches, which gives a spread of possible current positions; some branches end in a collision, marked by a red star.}
        \label{ch5:fig:state-space}
    \end{figure}

   \label{ch5:sec:risky-teleop-task}
        The objective of the risky teleoperation task is to navigate to the goal as quickly as possible without crashing into obstacles while operating under various network delays. A human operator controls a TurtleBot~4 robot from a different room and observes a video stream and a static map as shown in Fig.~\ref{ch5:fig:state-space}(a). The operator then uses a game controller to provide joystick commands to the robot that map to robot linear and angular velocities. The operator must navigate through three progressively more difficult layouts (see Fig.~\ref{ch5:fig:hardware-setup}), each with three different network delays.

        Network delay causes both the state observations sent from the robot to the operator and the actions sent from the operator to the robot to arrive late, each by a one-way delay of $\delay$ seconds. Thus, the operator must reason about the current, unobserved state of the robot to choose the action that best achieves the aforementioned objective. This reasoning compensates for the delay on the observation channel but leaves the delay on the action channel uncompensated. The robot's goal is to compensate for this action delay in a way that aligns with the human's risk preferences. A summary of this system is shown in Fig.~\ref{ch5:fig:delay-system}, while the remainder of this section details the modeling and control decisions.

        \paragraph{Human Model.} Given prospects about the current state, we assume that the human chooses the action that maximizes the risk-sensitive expectation (\ac{CPT} value) over \ctrack{1}{the} belief distribution, consistent with evidence that sensorimotor decisions are risk-sensitive and distort probabilities \cite{wu2009economic,nagengast2010risk,braun2011risk}. However, we assume that the human does not fully compensate for the delay their command incurs while crossing the network; this residual is the robot's to remove. This assumption rests on three premises, each supported by prior work:
            i) the operator observes only the combined round-trip lag between a command and \ctrack{1}{an} observation (i.e., uplink and downlink delays cannot be distinguished) \cite{sheridan1963remote,ferrell1965remote,sheridan1993space},
            ii) humans compensate for feedback delays with Bayesian internal forward models that predict the current state from delayed feedback and recent motor commands \cite{miall1993cerebellum,wolpert1995internal,kording2004bayesian},
            and iii) this compensation is incomplete when visual feedback delay disrupts manual tracking \cite{foulkes2000adaptation,miall2006adaptation}.
        The robot, which knows the network delay and senses its own state locally, is better placed to remove the residual delay, as in predictive displays, model-mediated teleoperation, and shared control under delay \cite{bejczy1990phantom,mitra2008model,storms2017shared}. This human model corresponds to the yellow block in Fig.~\ref{ch5:fig:delay-system}.

        \paragraph{Robot Goal.} While the human offsets the time-delayed observation and selects the best action, the robot's goal is to offset the delay on the human's chosen action, which would otherwise be received $\delay$ seconds after emission.
        To do this, we apply \ac{RSTOM} as a model of the human on the robot's side of the network (i.e., similar to a digital twin).
        This requires the robot to track the delayed observation and action history that the human currently holds on the other side of the network. With this requirement met, the robot can predict the \ctrack{1}{undelayed} action that the human is currently emitting. However, we acknowledge that this prediction may not be perfect and therefore fuse the delayed human action with the \ctrack{1}{undelayed} prediction of their action according to the shared control method described in Sec.~\ref{ch5:sec:action-fusion}.

\label{ch5:sec:setup}
    We cast delay compensation as a risk-sensitive action-prediction problem. Given a delayed observation $s_{t-\ndelay}$, where $\ndelay$ is the round-trip delay in steps \eqref{ch5:eq:delay-steps}, the history of issued actions $\ahist_t$, and a belief over robot dynamics $\dynparams$, forward inference of the current robot state $s_t$ yields a distribution over feasible robot states. The operator therefore faces a prospect over uncertain outcomes, the same decision structure modeled with \ac{CPT} in our prior work \cite{smith2025wrong,smith2025risk,smith2026beyond}. Consequently, a policy with any desired risk-sensitivity can be generated by selecting the corresponding \ac{CPT} parameters before training it with the risk-sensitive \ac{SAC} learner of Sec.~\ref{ch5:sec:learning}.

    \paragraph{Timestep and Delay.}
        The simulated environment advances in steps of fixed length $\dt$,
        \begin{equation}\label{ch5:eq:time}
            t\in\{0,1,\dots\},\qquad \dt=0.1\,\text{s},\qquad \Tmax=600,
        \end{equation}
        where $t$ is the step index and reaching the step limit $\Tmax$ truncates an episode but is not a terminal event. An episode terminates when the robot collides with an obstacle or comes within $\Rgoal=0.3$~m of the goal while maintaining a speed below $\vgoal=0.1$~m/s; we denote the set of terminal states by $\termstates$.
    The network delay $\delay\in\{0.1,0.3,0.5\}$~\ctrack{1}{s} is one-way, constant within a trial, and known. In training, the whole round trip is placed on the observation side and actions take effect immediately, so the observation delay in steps is
    \begin{equation}\label{ch5:eq:delay-steps}
        \ndelay=\round\!\Big(\frac{2\delay}{\dt}\Big)\in\{2,6,10\}.
    \end{equation}

    \paragraph{State-Action Space.}
        The true robot state, which the policy never observes directly, is
        \begin{equation}\label{ch5:eq:state}
            s_t=(\vel_t,\heading_t, \distgoal_t, \anggoal_t, \lidar_{1..12}), %
        \end{equation}
        with signed linear velocity $\vel$, robot heading $\heading$, remaining shortest-path distance to the goal $\distgoal$, bearing of the shortest path relative to the heading $\anggoal$, and twelve pseudo-lidar ranges $\lidar_{1..12}$. While goal guidance features $\distgoal$ and $\anggoal$ are computed from manually defined waypoints\footnote{These waypoints are recovered using motion capture during human experiments with real hardware.}, any path-planning algorithm, such as A$^*$ \cite{hart1968formal}, could be used. To keep angular features continuous for the neural networks, $\heading_t$ and $\anggoal_t$ are each encoded as a $(\sin,\cos)$ pair; this encoding is omitted from the notation for simplicity. An illustration of the full robot state can be found in Fig.~\ref{ch5:fig:state-space}(b). Although the human does not observe this state directly, we assume that it captures the human's situational awareness, formed from the provided map (see Fig.~\ref{ch5:fig:state-space}(a)) and kinesthetic motion, and their goal-tracking intentions well enough to reproduce the desired behaviors. The agent acts using a normalized joystick command
        \begin{equation}\label{ch5:eq:action}
            a_t=(\asteer,\avel)\in A=[-1,1]^2,
        \end{equation}
        where $\asteer$ commands the turn rate (steering) and $\avel$ commands the linear velocity.

        \paragraph{Robot Observation.}
        Because the agent only has access to delayed states $s_{t-\ndelay}$,
        \ctrack{1}{it} must keep track of its previous actions $\ahist_t=(a_{t-\ndelay},\dots,a_{t-1})\in[-1,1]^{2\ndelay}$ \ctrack{1}{to} reconstruct $s_t$ from $s_{t-\ndelay}$ and $\ahist_t$. We therefore define the agent's observation as $\obs_t=\obs(s_{t-\ndelay},\ahist_t)\in\obsspace=\R^{18+2\ndelay}$, which concatenates the 18 encoded state features with the action history.
        Given perfect knowledge of how the robot dynamics evolve, one could exactly reconstruct $s_t$. To define the robot dynamics, let $\dynparams=(\vmin,\vmax,\accmax,\angvelmax,\dasteer,\davel)$ be the reverse and forward speed limits ($\vmin<0$), the linear-acceleration limit, the turn-rate scale, and additive offsets on the two command axes.
        For a state $s$ and action $a$, one step of the differential-drive kinematics is
    \begin{equation}\label{ch5:eq:kinematics}
        \begin{aligned}
            \vcmd &= (\avel+\davel)\cdot\begin{cases}\vmax, & \avel+\davel\ge 0,\\ -\vmin, & \avel+\davel<0,\end{cases} \\
            \angvel' & = \angvelmax\,(\asteer+\dasteer),\\
            \vel' &= \vel+\clip\!\Big(\frac{\vcmd-\vel}{\dt},\,-\accmax,\,\accmax\Big)\dt,\\
            \headmid &= \heading+\tfrac12\,\angvel'\dt,\qquad
            \heading' = \wrap(\heading+\angvel'\dt),\\
            x' &= x+\vel'\cos\headmid\,\dt,\qquad
            y' = y+\vel'\sin\headmid\,\dt,
        \end{aligned}
    \end{equation}
    where $(x,y)$ is the robot position, $\vcmd$ is the commanded linear-velocity setpoint, $\angvel'$ is the resulting angular velocity, $\headmid$ is the midpoint heading used for integration, $\clip(\cdot,l,u)$ limits its argument to $[l,u]$, and $\wrap$ maps an angle to $[-\pi,\pi)$. We write \eqref{ch5:eq:kinematics} as $s'=\kin_{\dynparams}(s,a)$. 

    \paragraph{Dynamics Belief.}
    We assume that the human does not perfectly know the robot dynamics and instead maintains a belief over possible \ctrack{1}{dynamics} models. Formally, we model this uncertainty as each dynamics parameter being independently normally distributed with mean $\dynmean$ and standard deviation $\dynstd$ given in Table~\ref{ch5:tab:belief}. To approximate this belief distribution, at every step, $\nprospects=250$ parameter particles are drawn independently,
    \begin{equation}\label{ch5:eq:belief}
        \dynparams_i\sim\Normal\big(\dynmean,\ \operatorname{diag}\dynstd^2\big),\qquad i=1,\dots,\nprospects,
    \end{equation}
    and projected so that $\vmin\le0$ and $\vmax,\accmax,\angvelmax\ge0$.
    Each particle propagates the delayed state through the known action history.
    Starting from $\infer{s}_{t-\ndelay,i}=s_{t-\ndelay}$,
    \begin{equation}\label{ch5:eq:rollout}
        \infer{s}_{t'+1,i}=\kin_{\dynparams_i}\big(\infer{s}_{t',i},\,a_{t'}\big),\quad t'=t-\ndelay,\dots,t-1;\qquad
        \infer{s}'_i=\kin_{\dynparams_i}\big(\infer{s}_{t,i},\,a_t\big),
    \end{equation}
    so $\infer{s}_{t,i}$ is particle $i$'s belief sample of the current state and $\infer{s}'_i$ its sample of the next state. The parameters are redrawn at every step and held fixed over the roll-out in \eqref{ch5:eq:rollout}. The prospects of the transition $(\obs_t,a_t)$ are then defined, for $i=1,\dots,\nprospects$, as
    \begin{equation}\label{ch5:eq:prospects}
        r_i=r(\infer{s}_{t,i},\infer{s}'_i),\qquad
        \indc_i=\indc\big[\infer{s}'_i\in\termstates\big],\qquad
        \obs'_i=\obs\big(\infer{s}_{t-\ndelay+1,i},\,\ahist_{t+1}\big),
    \end{equation}
    with $\ahist_{t+1}=(a_{t-\ndelay+1},\dots,a_t)$ and $r_i$ the reward of prospect $i$ under \eqref{ch5:eq:reward}. All three components of prospect $i$ come from the same particle, and each prospect's terminal flag $\indc_i$ is evaluated independently. Figure~\ref{ch5:fig:state-space}(c) illustrates the construction. The true robot follows the same kinematics with the mean parameters,
    \begin{equation}\label{ch5:eq:true-dynamics}
        s_{t+1}=\kin_{\dynmean}(s_t,a_t),
    \end{equation}
    where $\dynmean$ is the mean of the dynamics belief in Table~\ref{ch5:tab:belief}. The episode itself follows the true robot \eqref{ch5:eq:true-dynamics}, and ends when $s_{t+1}\in\termstates$ or when $t$ reaches $\Tmax$ (truncation).

    \begin{table}[tbp]
    \centering
    \caption[Belief over Robot Dynamics]{Dynamics belief: mean and standard deviation of each component of $\dynparams$.}\label{ch5:tab:belief}
    \begin{tabular}{lcc}
        \toprule
        Parameter & Mean & Std.\ dev.\\
        \midrule
        $\vmin$ (m/s) & $-0.23$ & $0.046$\\
        $\vmax$ (m/s) & $0.46$ & $0.092$\\
        $\accmax$ (m/s$^2$) & $0.9$ & $0.45$\\
        $\angvelmax$ (rad/s) & $1.9$ & $0.8$\\
        $\dasteer$ & $0$ & $0.05$\\
        $\davel$ & $0$ & $0.05$\\
        \bottomrule
    \end{tabular}
\end{table}

\paragraph{Reward.}
    The reward $r(s,s')$ for a transition $s\to s'$ has five components.
    Sparse rewards for collisions $\rcol(s')=-100$ and reaching the goal $\rgoal(s')=5$ are provided when the robot in $s'$ collides with obstacles in the environment or is within $\Rgoal=0.3$~m of the goal location with a speed $|\vel'|$ below $\vgoal=0.1$~m/s, respectively.
    These rewards are zero otherwise.
    Dense rewards provided every timestep include a
        time-cost reward $\timecost=-0.5$ to encourage faster task completion,
        \ctrack{1}{a goal-progress} reward $\rprog(s,s')$,
        and a reward for slowing down \ctrack{1}{within} the desired goal radius $\rstop(s,s')$.
    The latter two rewards are potential-based:
    \begin{equation}\label{ch5:eq:shaped-reward}
        \begin{aligned}
        \rprog(s,s') &= 40 \Big(\,\frac{\distgoal(s)-\distgoal(s')}{\Lmax}\Big), \\
        \rstop(s,s') &= 5 \Big( \,\indc\big[\distgoal(s) < \Rgoal\big]\frac{|\vel|-|\vel'|}{\vref}\Big),
        \end{aligned}
    \end{equation}
    where $\Lmax$ is the maximum path distance to the goal in the layout and $\vref=\mu_{\vmax}+2\sigma_{\vmax}=0.644$~m/s is a velocity normalizer equal to the forward speed limit two standard deviations above its belief mean.
    The total reward for a transition $s\to s'$ is
      \begin{equation}\label{ch5:eq:reward}
        \begin{aligned}
        r(s,s')= \rcol(s') +\rgoal(s') + \rprog(s,s') + \rstop(s,s') + \timecost.
        \end{aligned}
    \end{equation}
    Notably, $\rprog(s,s')$ and $\rstop(s,s')$ are shaped rewards multiplied by a shaping coefficient $\cshape$ that is annealed from 10 to 1 during training to encourage faster initial learning of task policies.

\section{Delay Compensation Pipeline}\label{ch5:sec:pipeline}

    The formulation rests on one modeling choice. A reinforcement-learning agent is trained as a \emph{synthetic human}: a driver that teleoperates the robot through a network delay and must act on delayed feedback. At deployment, the robot holds only the delayed human command, and it uses this synthetic-human model to predict the command that the human is applying now, on the other side of the network. In shared control, the agent is therefore a predictor of the current human command, not an autonomous driver. However, we train the agent as a driver in simulation to generate a population that spans the possible space of risk-sensitive policies.

\subsection{Risk-Sensitive Reinforcement Learning}\label{ch5:sec:learning}

\subsubsection{Cumulative Prospect Theory}\label{sec:CPT-formulation}

    \srcblock{S019}Let $\boldsymbol{\mathcal{X}}$ denote the support of a discrete random variable with probability $p_i$ of having utility $\mathcal{X}_i$ \ctrack{1}{such that} $\{\mathcal{X}_i,p_i\}\in \boldsymbol{\mathcal{X}}$.
    Following \cite{tversky1992advances}, we then define the transformations on utility and probability.
    
    \begin{definition}\label{ch2:def:utility-weight}\srcblock{S020}
      \textit{ Let $u^\splus(\cdot)$ and $u^\sdash(\cdot)$ denote the \textit{utility transformations} applied to what the agent perceives as gains and losses, respectively, and be defined as:
       \begin{equation} \label{ch2:eq:utility-weight}
           \begin{aligned}
               u^\splus(\mathcal{X}_i) = (\mathcal{X}_i-b)^{\eta^\splus};\quad
               u^\sdash(\mathcal{X}_i) = \ell |\mathcal{X}_i-b|^{\eta^\sdash},
           \end{aligned}
       \end{equation}
       }
    \end{definition}
    where $\eta^\splus,\eta^\sdash\in [0,1]$ account for diminishing sensitivity of utility
    as it moves farther from the reference point $b\in(-\infty,\infty)$ and $\ell\in[0,\infty)$ asymmetrically weights losses.
    
    \srcblock{H018}Here, the reference point $b$ captures the \textit{framing effect} \cite{tversky1981framing}, $\ell$ captures \textit{loss aversion} ($\ell>1$ risk-averse; $\ell<1$ risk-seeking), and $\eta^\splus,\eta^\sdash$ capture \textit{diminishing sensitivity}\ctrack{1}{:} the tendency to perceive differences between large values as less significant than between small values (e.g., $\$111-\$101 < \$11-\$1$) \cite{kahneman2013prospect}.
    
\begin{figure}
        \centering
        \includegraphics[width=0.8\textwidth]{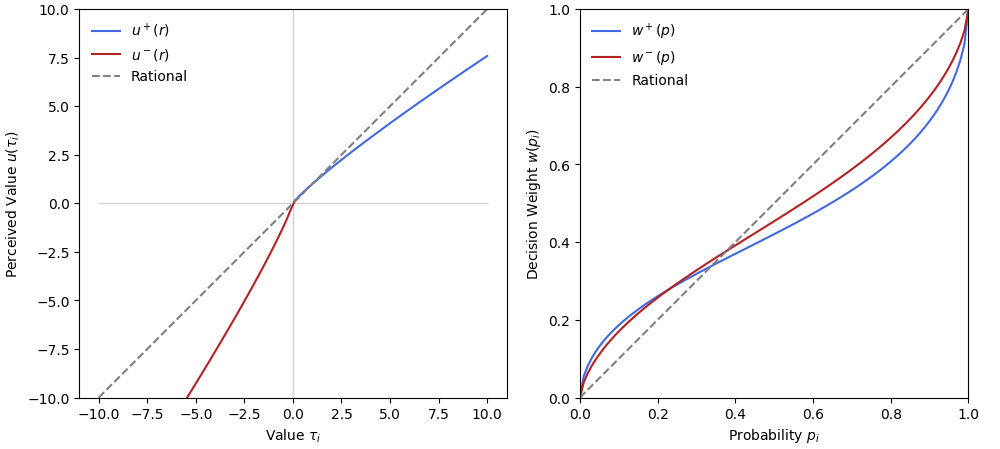}
        \caption[Prospect Curves]{\ctrack{1}{Prospect curves} parameterized by the median estimates from \cite{tversky1992advances}.}
        \Description{Two line plots of the cumulative prospect theory transformations with the median parameters of Tversky and Kahneman. The left plot shows perceived value against value from minus 10 to 10: the curve for gains rises more slowly than the dashed rational identity line, and the curve for losses falls more steeply, which shows diminishing sensitivity and loss aversion. The right plot shows decision weight against probability from 0 to 1: the weighting curves for gains and losses have an inverted S shape that lies above the dashed identity line for small probabilities and below it for moderate and large probabilities.}
        \label{fig:prospect-curves}
    \end{figure}

    \begin{definition}\label{ch2:def:prob-weight}\srcblock{S021}
         \textit{Let $w^\splus(\cdot)$ and $w^{-}(\cdot)$ denote the \textit{probability transformations} applied to what the agent perceives as gains and losses, respectively, and be defined as:
       \begin{equation}\label{ch2:eq:prob-weight}
           \begin{aligned}
               w^\splus(p_i) =\frac{p_i^{\delta^\splus}}{(p_i^{\delta^\splus}+(1-p_i)^{\delta^\splus})^{1/\delta^\splus}};\quad
               w^\sdash(p_i) =\frac{p_i^{\delta^\sdash}}{(p_i^{\delta^\sdash}+(1-p_i)^{\delta^\sdash})^{1/\delta^\sdash}},
           \end{aligned}
       \end{equation}
          }
    \end{definition}
    where $\delta^\splus,\delta^\sdash\in [0,1]$ apply inverted S-shaped transformations \ctrack{1}{to} probabilities that \ctrack{1}{overestimate} small probabilities and \ctrack{1}{underestimate} large probabilities. These transformations capture the \textit{certainty and pseudo-certainty effects} \cite{tversky1989rational}. Examples of these transformations can be found in Fig.~\ref{fig:prospect-curves}.
    These utility and weighting functions constitute the standard formulation of prospect theory \cite{kahneman2013prospect}. To handle more than two prospects, expectations are taken over the cumulative probability distributions.
     \begin{definition}\label{ch2:def:cpt-expectation}
        \textit{
        Let $\boldsymbol{\mathcal{X}}$ be arranged in increasing order of $\mathcal{X}_i$ s.t. $\mathcal{X}_1\leq\mathcal{X}_2\leq...\leq \mathcal{X}_K$ and $l$ be the index where $\mathcal{X}_i\leq b$.
        Also, define $F_k:=\sum_{i=1}^k p_i \;\forall\;k\leq l$ and $\sum_{i=k}^K p_i \;\forall\;k>l$ as the cumulative probability distributions for losses and gains, respectively.
        We then define \ctrack{1}{the \ac{CPT} expectation} of $\boldsymbol{\mathcal{X}}$ as $\rho_{cpt}(\boldsymbol{\mathcal{X}})$:
         \begin{equation}\label{eq:cpt_expectation}
            \begin{aligned}
                \rho_{cpt}(\boldsymbol{\mathcal{X}}) =\;
                &\Big(\sum\limits_{i=l+1}^{K-1} u^{\splus}(\mathcal{X}_i)\big(w^\splus(F_i)- w^{\splus}(F_{i+1})\big)+u^\splus(\mathcal{X}_K)w^\splus\big(p_K\big)\Big)\\
                &- \Big(u^\sdash(\mathcal{X}_1)w^\sdash(p_1)+\sum\limits_{i=2}^l u^\sdash(\mathcal{X}_i)(w^\sdash(F_i)-w^\sdash(F_{i-1})\Big)
            \end{aligned}
        \end{equation}
        }
     \end{definition}
    where $u^\splus,u^\sdash:\mathbb{R}\rightarrow\mathbb{R}_{+}$ are continuous, have \ctrack{1}{bounded moments such that} $u^\splus(\mathcal{X}_i)=0 \;\forall\; \mathcal{X}_i\leq b$ and $u^\sdash(\mathcal{X}_i)=0 \;\forall\; \mathcal{X}_i > b\;$, and are monotonically non-decreasing otherwise.
        Also, we assume the probability weighting functions $w^\splus,w^\sdash:[0,1]\rightarrow [0,1]$ are Lipschitz continuous \cite{prashanth2016cumulative} and non-decreasing such that they satisfy $w^\splus(0),w^\sdash(0)=0$ and $w^\splus(1),w^\sdash(1)=1$.
        In \cite{prashanth2016cumulative}, they also propose that these probability weighting functions are \ctrack{1}{H\"older} continuous.

    Each policy has its own \ac{CPT} parameters $\cptparams=(\rref,\loss,\etap,\etam,\deltap,\deltam)$, namely the reference point $\rref$, loss aversion $\loss$, diminishing-sensitivity exponents $\etap,\etam$, and probability-weighting parameters $\deltap,\deltam$ of Sec.~\ref{sec:CPT-formulation}, and is trained on the delayed navigation task with a \ac{SAC} learner \cite{haarnoja2018soft} whose critic regresses onto a \ac{CPT} value. The actor $\policy_{\actorparams}$ is a tanh-squashed Gaussian; its deterministic mean action is $\meanact{\policy}(\obs)$, the tanh of the Gaussian mean. Two critics $Q_{\netw_1},Q_{\netw_2}$ with target copies $Q_{\nettgt_1},Q_{\nettgt_2}$ approximate the \ac{CPT} action-value function $\Qcpt$, and $\enttemp$ is the entropy temperature. All networks take $\nrm(\obs)$ as input, where $\nrm$ min-max normalizes each observation feature to $[-1,1]$ using the bounds $\omin$ and $\omax$. 

    \subsubsection{\ctrack{1}{Soft Actor-Critic}}
    For a stored transition $\big(\obs,a,\{r_i,\obs'_i,\indc_i\}_{i=1}^{\nprospects}\big)$ in the replay buffer $\buffer$, draw $a'_i\sim\policy_{\actorparams}(\cdot\mid\obs'_i)$ and form one soft TD-target prospect per particle,
    \begin{equation}\label{ch5:eq:td-target}
        \tdt_i=r_i+(1-\indc_i)\,\discount\Big(\min\big(Q_{\nettgt_1},Q_{\nettgt_2}\big)(\obs'_i,a'_i) - \mathcal{L}_{ent}\Big),
    \end{equation}
    where each particle also has entropy loss $\mathcal{L}_{ent} = \enttemp\log\policy_{\actorparams}(a'_i\mid\obs'_i)$. 
    The critic target is then the \ctrack{1}{\ac{CPT}} value of the set $\tdts=\{\tdt_i\}_{i=1}^{\nprospects}$,
    \begin{equation}\label{ch5:eq:critic-target}
       Q_{targ} =  \cptval(\tdts) + \mathcal{L}_{ent} =\cptval(\tdt_1,\dots,\tdt_{\nprospects}),
    \end{equation}
    where the critic loss $\mathcal{L}_Q$ is defined as
    \begin{equation}\label{ch5:eq:loss-critic}
            \mathcal{L}_Q = \mathbb{E}_{\buffer}\Big[\big(Q_{\netw_1}(\obs,a)-Q_{targ}\big)^2
        +\big(Q_{\netw_2}(\obs,a)-Q_{targ}\big)^2 \Big].
    \end{equation}
    The actor loss is subsequently defined as
    \begin{equation}\label{ch5:eq:loss-actor}
        \mathcal{L}_\policy = \mathbb{E}_{\obs\sim\buffer,\ a\sim\policy_{\actorparams}(\cdot\mid\obs)}\Big[\enttemp\log\policy_{\actorparams}(a\mid\obs)-\min\big(Q_{\netw_1},Q_{\netw_2}\big)(\obs,a)\Big] + \mathcal{L}_{caps},
    \end{equation}
    where $\mathcal{L}_{caps} = 2\big(\Ltemp+\Lspat\big)$ is a regularizer whose temporal ($\Ltemp$) and spatial ($\Lspat$) smoothness terms stabilize learning \cite{mysore2021regularizing}.
    Finally, we denote the entropy-temperature loss as
    \begin{equation}\label{ch5:eq:loss-temp}
        \mathcal{L}_\enttemp = \mathbb{E}_{\obs\sim\buffer,\ a\sim\policy_{\actorparams}(\cdot\mid\obs)}\Big[-e^{\log\enttemp}\big(\sg[\log\policy_{\actorparams}(a\mid\obs)]+\enttarget\big)\Big],\qquad \enttarget=-\dim A=-2,
    \end{equation}
    where $\enttarget$ is the target entropy, $\sg$ denotes the stop-gradient, and $\mathcal{L}_Q$, $\mathcal{L}_\policy$, and $\mathcal{L}_\enttemp$ are all optimized with Adam \cite{kingma2015adam}.

    \subsubsection{Sample-Based CPT Value.}
    In contrast with prior formulations, the continuous state and action spaces prevent us from explicitly computing the \ac{CPT} value. Thus, the sample-based estimator proposed in \cite{prashanth2016cumulative} is used. Let the prospects be sorted, $\tdt_1\le\dots\le\tdt_{\nprospects}$, and let $\lossidx$ be the index of the last prospect with $\tdt_i\le\rref$. The reference point is the prospect mean, $\rref=\frac{1}{\nprospects}\sum_{i}\tdt_i$, for every \ctrack{1}{\ac{CPT}} policy. With the utility transforms $\utilp(\tdt)=|\tdt-\rref|^{\etap}$ and $\utilm(\tdt)=\loss\,|\tdt-\rref|^{\etam}$ of \eqref{ch2:eq:utility-weight} and the probability weighting of \eqref{ch2:eq:prob-weight},
    \begin{equation}\label{ch5:eq:cpt-sample}
        \begin{aligned}
        \cptval(\tdts)=\sum_{i=\lossidx+1}^{\nprospects}&\utilp(\tdt_i)\Big[\pwp\Big(\tfrac{\nprospects+1-i}{\nprospects}\Big)-\pwp\Big(\tfrac{\nprospects-i}{\nprospects}\Big)\Big] \\
        &-\sum_{i=1}^{\lossidx}\utilm(\tdt_i)\Big[\pwm\Big(\tfrac{i}{\nprospects}\Big)-\pwm\Big(\tfrac{i-1}{\nprospects}\Big)\Big]
        +\rref.
        \end{aligned}
    \end{equation}
    This estimator departs from the formulation in \cite{smith2025risk, smith2026beyond} in two ways. First, every prospect has equal probability $p_i=1/\nprospects$, so cumulative probabilities enter only through the quantile grid $i/\nprospects$. Second, the reference point $\rref$ is set dynamically to the mean of the prospects being evaluated and is added back after the \ac{CPT} transformation. With neutral parameters ($\loss=\etap=\etam=\deltap=\deltam=1$), \eqref{ch5:eq:cpt-sample} therefore returns the sample mean $\frac{1}{\nprospects}\sum_i\tdt_i$.

    \subsubsection{Policy Population.}
\begin{figure}[H]
        \centering
        \includegraphics[width=0.99\linewidth]{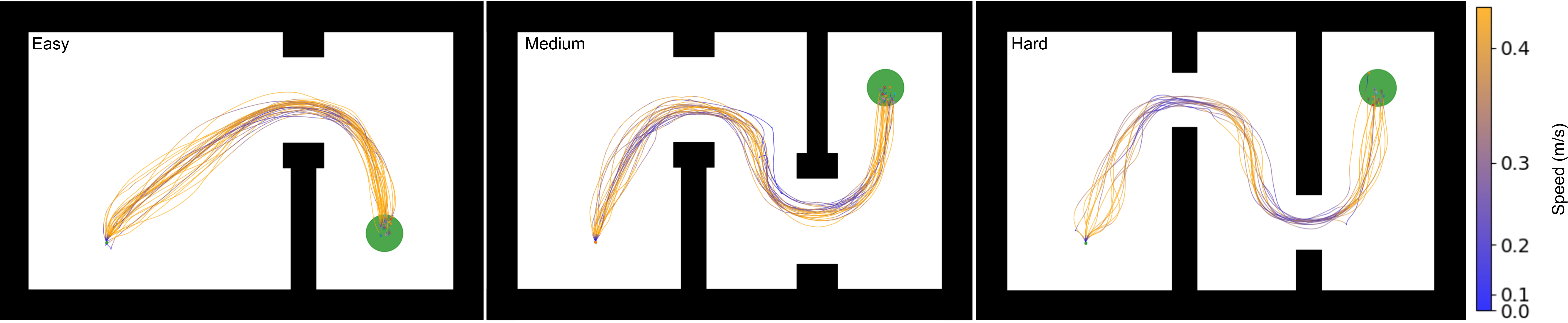}
        \caption[Examples of trained trajectories]{\revii{Examples of trained trajectories for Easy, Medium, and Hard layouts at $\ndelay = 10$. Each policy provides a slightly different tradeoff between acceptable speed and distance to an obstacle, depending on its CPT-based risk perceptions.}}
        \Description{Three top-down maps of the easy, medium and hard layouts, each with black walls and obstacles, a start point on the left and a green goal circle. Each map overlays the paths of many trained policies from the start to the goal. The paths form a band that curves around the obstacles, with some policies passing closer to the obstacles than others. Path color follows a color bar from blue at 0 to orange at about 0.45.}
        \label{ch5:fig:trajectories}
    \end{figure}

        For each layout and delay, 32 policies are trained to span a space of \ctrack{1}{\ac{CPT}} parameters
        defined by the Cartesian product of
            $\loss\in\{0.44,2.25\}$,
            $\etap,\etam\in\{0.88,1\}$,
            $\deltap\in\{0.61,1\}$, and
            $\deltam\in\{0.69,1\}$.
        Additionally, a single \ctrack{1}{\ac{EUT}} policy $\polN$ is trained with $\rref=0$ and $\loss=\etap=\etam=\deltap=\deltam=1$ for a total of $\nexp=\numexperts$ policies in the candidate set $\cands=\{\policy_1,\dots,\policy_{\nexp}\}$. Examples of how a space of policies can represent varying modes of risk-sensitivity can be found in Fig.~\ref{ch5:fig:trajectories}.
        
    \subsection{Risk-Sensitive Action Inference}\label{ch5:sec:inference}
    The human command is modeled as a convex combination of the experts' mean actions plus isotropic Gaussian noise, $a_t=\expmat_t\weightexpert+\boldsymbol{\epsilon}_t$ with $\boldsymbol{\epsilon}_t\sim\Normal(0,\noisestd^2\eye_2)$, where $\expmat_t=[\meanact{1}(\obs_t),\dots,\meanact{\nexp}(\obs_t)]\in\R^{2\times\nexp}$ stacks the experts' mean actions and $\weightexpert\in\R^{\nexp}$ is the weight vector. The weights have the prior $\weightexpert\sim\Normal(\frac{1}{\nexp}\onevec_\nexp,\priorstd^2\eye_\nexp)$ with $\priorstd=0.3$, and the noise standard deviation $\noisestd$ has a uniform prior on the grid $\sigmagrid$ of 40 log-spaced values in $[10^{-3},0.3]$. The goal of the inference step is then to infer the expert weights $\weightexpert$, and possibly $\noisestd$, such that the predicted action $\infer{a}_t=\expmat_t\infer{\weightexpert}_t$ approximates $a_t$.

    In the simulated experiments in Sec.~\ref{ch5:sec:simulated-experiments}, six inference algorithms (Bayes-LR, Bayes-LR-1H, a Multi-Layer Perceptron, a Variational Autoencoder, a Transformer, and a Vector-Quantized Behavior Transformer)
    are compared against two baselines: an Oracle that knows the true weights but not the noise, and an \ac{EUT} baseline that places all weight on the \ac{EUT} policy, for \numFM methods in total. At the start of each trial of the human experiments, any running inference about the human is \ctrack{1}{reset to} its initial condition.

    Unlike Bayes-LR, the four learned forward models do not infer $\weightexpert$. They are trained by behavior cloning \cite{pomerleau1991efficient} on roll-outs of synthetic operators that mix the candidate policies $\cands$ with command noise (Sec.~\ref{ch5:sec:analysis-sim}), and they predict the command directly, $\infer{a}_t=f_\psi(\boldsymbol{\xi}_t)$, from the window
    \begin{equation}\label{ch5:eq:fm-window}
        \boldsymbol{\xi}_t=\big((\obs_{t-L},a_{t-L}),(\obs_{t-L+\Delta L},a_{t-L+\Delta L}),\dots,(\obs_{t-\Delta L},a_{t-\Delta L}),\,\obs_t\big),
    \end{equation}
    which holds $L/\Delta L$ past observation-command pairs and the current observation. We use $L=\Delta L=\ndelay$, so the window holds the pair from $\ndelay$ steps ago and $\obs_t$, whose action history $\ahist_t$ already contains the $\ndelay$ most recent commands. We use this short window because longer histories added little: in a preliminary sweep that scored every setting on the same held-out windows, histories of 2 to 3~s with spacings from 0.3 to 3~s changed the test \ac{MSE} of an MLP by less than 2\%. The parameters $\psi$ are fixed after training, so $f_{\mathrm{upd}}$ is empty and $f_{\mathrm{pred}}$ is one forward pass. The MLP and Transformer minimize the mean squared error
    \begin{equation}\label{ch5:eq:fm-mse}
        \mathcal{L}_{\mathrm{MSE}}(\psi)=\frac{1}{N}\sum_{i=1}^{N}\big\lVert a_i-f_\psi(\boldsymbol{\xi}_i)\big\rVert_2^2
    \end{equation}
    over the $N$ training windows. The training and test procedure is described in Sec.~\ref{ch5:sec:analysis-sim} and the hyperparameters in Appendix~\ref{app:hpo}. A brief formulation of each algorithm can be found below:

     \begin{enumerate}
        \item  \textbf{Oracle:} An upper-bound control that knows the true weights: $\infer{\weightexpert}_t=\weightexpert_i$, with no update. Noise is unknown and unmodeled.
        \item  \textbf{EUT:} A baseline that assumes a rational operator: $\infer{\weightexpert}_t=\mathbf{e}_{k_{\mathrm{EUT}}}$, a one-hot vector on the risk-neutral expert $\polN$, whose \ctrack{1}{\ac{CPT}} parameters reduce to expected utility theory \cite{vonneumann1944theory,tversky1992advances}, with no update.

        \item \textbf{Bayes-LR:} Bayesian linear regression \cite{bishop2006pattern} over all \newtext{$\nexp$} weights,
    \begin{equation}\label{ch5:eq:bayes-lr}
        \newtext{a_t\sim\Normal(\expmat_t\weightexpert,\noisestd^2\eye_2),\qquad \weightexpert\sim\Normal\big(\tfrac{1}{\nexp}\onevec_\nexp,\priorstd^2\eye_\nexp\big),}
    \end{equation}
    with \newtext{$\priorstd=0.3$}. $f_{\mathrm{upd}}$ accumulates the sufficient statistics \newtext{$\suffG_t=\sum_{t'<t}\expmat_{t'}^\top\expmat_{t'}$ and $\suffq_t=\sum_{t'<t}\expmat_{t'}^\top a_{t'}$; $\infer{\noisestd}$} maximizes the marginal likelihood over \newtext{$\sigmagrid$} \cite{mackay1992bayesian}. Given the Gaussian posterior \newtext{$\Normal(\postmean_t,\postprec_t^{-1})$, with}
    \begin{equation}\label{ch5:eq:bayes-lr-post}
        \newtext{\postprec_t=\frac{\suffG_t}{\infer{\noisestd}^2}+\frac{\eye_\nexp}{\priorstd^2},\qquad \postmean_t=\postprec_t^{-1}\Big(\frac{\suffq_t}{\infer{\noisestd}^2}+\frac{\onevec_\nexp}{\nexp\priorstd^2}\Big)},
    \end{equation}
    $f_{\mathrm{pred}}$ returns its mode on the simplex \newtext{$\simplex$} allowing us to recover the weights
    \begin{equation}\label{ch5:eq:bayes-lr-mode}
        \newtext{\infer{\weightexpert}_t=\arg\min_{\weightexpert\in\simplex}(\weightexpert-\postmean_t)^\top\postprec_t(\weightexpert-\postmean_t),}
    \end{equation}
    which is solved by non-negative least squares \cite{lawson1974solving}.
    \item \textbf{Bayes-LR-1H:} The same Bayes-LR regression restricted to one-hot weights, i.e., Bayesian model averaging over single experts \cite{hoeting1999bayesian}:
    \begin{equation}\label{ch5:eq:bayes-lr-1h}
        \newtext{\begin{gathered}p(k,\noisestd\mid a_{<t})\propto\prod_{t'<t}\Normal\!\left(a_{t'};\meanact{k}(\obs_{t'}),\noisestd^2\eye_2\right),\\ \infer{\weightexpert}_t=\mathbf{e}_{k^*},\qquad k^*=\arg\max_k\sum_{\noisestd\in\sigmagrid}p(k,\noisestd\mid a_{<t}).\end{gathered}}
    \end{equation}

    \item \textbf{Multi-Layer Perceptron:} A feed-forward baseline that maps the flattened window $\operatorname{vec}(\boldsymbol{\xi}_t)\in\R^{62}$ through two hidden ReLU layers of 256 units to $\infer{a}_t$, trained with \eqref{ch5:eq:fm-mse}. It tests whether a flat history is sufficient.

    \item \textbf{Variational Autoencoder:} A variational autoencoder \cite{kingma2014auto} whose encoder maps $\operatorname{vec}(\boldsymbol{\xi}_t)$ to a Gaussian $q_\psi(\mathbf{z}\mid\boldsymbol{\xi}_t)=\Normal\big(\mathbf{m}_\psi(\boldsymbol{\xi}_t),\operatorname{diag}\mathbf{s}^2_\psi(\boldsymbol{\xi}_t)\big)$ over a 32-dimensional latent, and whose decoder maps a sample $\mathbf{z}$ to $\infer{a}_t$. It is trained with
    \begin{equation}\label{ch5:eq:fm-vae}
        \mathcal{L}_{\mathrm{VAE}}=\mathcal{L}_{\mathrm{MSE}}+\beta_{\mathrm{KL}}\frac{1}{N}\sum_{i=1}^{N}D_{\mathrm{KL}}\big(q_\psi(\mathbf{z}\mid\boldsymbol{\xi}_i)\,\big\|\,\Normal(0,\eye)\big),\qquad \beta_{\mathrm{KL}}=0.01,
    \end{equation}
    and predicts from the latent mean $\mathbf{z}=\mathbf{m}_\psi(\boldsymbol{\xi}_t)$. Because the encoder sees only the window and not the command, the latent acts as a regularizing bottleneck rather than a model of several possible commands.

    \item \textbf{Transformer:} Each pair in $\boldsymbol{\xi}_t$, and $\obs_t$ with a zero command, forms one token, which is projected and given a sinusoidal position encoding. A causal Transformer encoder \cite{vaswani2017attention} with 3 layers and 8 heads processes the tokens, and a linear head maps the output at the token of $\obs_t$ to $\infer{a}_t$. It is trained with \eqref{ch5:eq:fm-mse} and tests whether attention across history tokens helps.

    \item \textbf{Vector-Quantized Behavior Transformer:} VQ-BeT \cite{lee2024behavior} extends BeT \cite{shafiullah2022behavior} to represent several possible commands. A residual vector-quantized autoencoder \cite{vandenoord2017neural} is first trained on the training commands and then frozen. It encodes each command as two discrete codes $(c_1,c_2)$, taken from two codebooks of $C=32$ vectors $\mathbf{e}^{(1)}_j,\mathbf{e}^{(2)}_j$. A causal Transformer over the same tokens predicts a distribution over each code and one offset $\mathbf{d}^{(k)}_j\in\R^2$ for every code $j$. The prediction decodes the most likely codes $(\hat c_1,\hat c_2)$ and adds their offsets,
    \begin{equation}\label{ch5:eq:fm-vqbet}
        \infer{a}_t=\operatorname{dec}\big(\mathbf{e}^{(1)}_{\hat c_1}+\mathbf{e}^{(2)}_{\hat c_2}\big)+\mathbf{d}^{(1)}_{\hat c_1}+\mathbf{d}^{(2)}_{\hat c_2}.
    \end{equation}
    It is trained with focal losses \cite{lin2017focal} on the two codes plus a weighted $L_1$ error of \eqref{ch5:eq:fm-vqbet}; the weights are given in Appendix~\ref{app:hpo}.

    \end{enumerate}

    \subsection{Shared Control Framework}\label{ch5:sec:action-fusion}
    At deployment, the controller runs one step per tick $t$ (period $\dt$). In each trial the one-way delay $\delay$ is known and $\ndelay$ follows \eqref{ch5:eq:delay-steps}. The robot agent is either the \ctrack{1}{\ac{EUT}} agent (the single policy $\polN$) or the \ac{RSTOM} agent (\ctrack{1}{which mixes} the expert set $\cands$ according to weights recovered from Bayes-LR). Its prediction is $\infer{a}_t=\meanact{\polN}(\obs_t)$ for the \ac{EUT} agent and $\infer{a}_t=\expmat_t\infer{\weightexpert}_t$ for the \ac{RSTOM} agent. Delays are expressed in ticks: $\delayticks=\delay/\dt$ is the one-way delay, so $t-\delayticks$ is the tick one one-way delay ago.
    Each observation feature takes the sample nearest to $\ndelay$ ticks ago, and $\ahist_t$ holds the last $\ndelay$ commands sent to the robot, that is, the executed commands of \eqref{ch5:eq:fusion}.
    The robot holds the human command from one one-way delay ago, $a_{t-\delayticks}$, defined as the human command nearest to tick $t-\delayticks$, and uses $(0,0)$ in the fusion if no such sample exists.

    \paragraph{Arbitration in Shared Control.}
    The executed command blends the delayed human command with the current prediction \cite{dragan2013policy}. The arbitration function used here is as follows. Write $(\asteer,\avel)$ for the steering and velocity components of $a_{t-\delayticks}$. The human's activity on each axis gates the agent's share through activation gates $\gate_\angvel,\gate_\vel$, with a cross-axis leak that yields the leak-gated activations $\leakgate_\angvel,\leakgate_\vel$:
    \begin{equation}\label{ch5:eq:gates}
        \begin{aligned}
        \gate_\angvel&=1-e^{-|\asteer|/\cact},&
        \gate_\vel&=1-e^{-|\avel|/\cact},\\
        \leakgate_\angvel&=1-(1-\gate_\angvel)(1-\cleak\,\gate_\vel),&
        \leakgate_\vel&=1-(1-\gate_\vel)(1-\cleak\,\gate_\angvel),
        \end{aligned}
    \end{equation}
    with activation scale $\cact=0.04$ and leak $\cleak=0.5$. Confidence $\conf_t$ in the predictor is based on an exponential moving average $\errema_t$ of its squared error on the time-aligned delayed pair, updated only while the human is active:
    \begin{equation}\label{ch5:eq:confidence}
        \errema_t=\errema_{t-1}+\cema\,\max(\gate_\angvel,\gate_\vel)\Big(\big\lVert\infer{a}_{t-\delayticks}-a_{t-\delayticks}\big\rVert^2-\errema_{t-1}\Big),\quad
        \conf_t=e^{-\errema_t/\errema_0},
    \end{equation}
    with rate $\cema=0.1$ and $\errema_0=0.95^2=0.9025$, which is also the value of $\errema_t$ at the start of each trial. The update runs only when the joystick is live and both delayed samples exist. The per-axis arbitration weights are
    \begin{equation}\label{ch5:eq:arbitration}
        \arb_\angvel=\clip\big(\arbmax\,\conf_t\,\leakgate_\angvel,\,0,\,\arbmax\big),\;
        \arb_\vel=\clip\big(\arbmax\,\conf_t\,\leakgate_\vel,\,0,\,\arbmax\big),\; \arbmax=0.9,
    \end{equation}
    and both are 0 when the joystick is silent, \ctrack{1}{the} takeover button is held (i.e., the operator is disabling assistance), or no prediction is available.

    \paragraph{Action Fusion and Execution.}
    The executed command of either robot agent fuses the delayed human command with the \emph{current} prediction:
    \begin{equation}\label{ch5:eq:fusion}
        a^*_{t}=a_{t-\delayticks}+\operatorname{diag}(\arb_\angvel,\arb_\vel)\big(\infer{a}_{t}-a_{t-\delayticks}\big).
    \end{equation}
    The executed command is then applied through the robot dynamics \eqref{ch5:eq:kinematics} and logged as the executed action, so it enters the action history $\ahist$.

\section{Methods}\label{ch5:sec:methods}
This section describes the two experiments that evaluate the delay-compensation pipeline of Sec.~\ref{ch5:sec:pipeline}. The simulated experiments (Sec.~\ref{ch5:sec:analysis-sim}) generate synthetic operators by mixing candidate policies, train the learned forward models on their roll-outs, and test every inference algorithm on held-out episodes with 4-fold cross-validation to select the most accurate algorithm that meets the real-time requirement. The human experiments (Sec.~\ref{ch5:sec:human-methods}) then deploy the selected algorithm in a between-subjects study that compares an \ac{RSTOM} partner with an \ac{EUT} partner. We describe the study design, procedure, measures of performance, risk alignment, and trust, and the hypotheses H1--H8 in turn.
    \subsection{Simulated Experiments}\label{ch5:sec:analysis-sim}
    The simulated experiments select the inference algorithm most likely to perform best with real operators. Each algorithm is evaluated on how well it recovers the mixing weights and actions of unseen synthetic agents, formed by mixing randomly sampled candidate policies. Among the algorithms that meet the real-time requirement, the most accurate is selected.

    \subsubsection{Synthetic Operators} For testing, the expert library $\cands$ contains $\nexp=\numexperts$ \ac{CPT}-\ac{SAC} policies trained on the same layout and delay (the medium layout with $\ndelay=6$, i.e., $\delay=0.3$~s). This layout and delay were selected \ctrack{1}{because} they lie at the center of both layout difficulty and tested delays and minimize the maximum distributional shift to other layout $\times$ delay settings. 
    Expert $k$ outputs a mean action $\meanact{k}(\obs_t)$ given the observation $\obs_t$; these are stacked into $\expmat_t$ as in Sec.~\ref{ch5:sec:inference}.
    For operator $i$, a subset of expert indices $\subexperts_i\subseteq\{1,\dots,\nexp\}$ with $|\subexperts_i|\in\{1,2,3\}$ is sampled without replacement, and its weights are drawn as $\weightexpert_{i,\subexperts_i}\sim\mathrm{Dir}(\onevec)$, with $\weightexpert_{i,k}=0$ for $k\notin\subexperts_i$. Each operator also has its own command-noise level $\noisestd_i\in[0.02,0.05]$. At every step, the operator executes the clipped, noisy blend
    \begin{equation}\label{ch5:eq:synthetic-operator}
        a_t=\clip\big(\expmat_t\weightexpert_i+\boldsymbol{\epsilon}_t,\,-1,\,1\big),\qquad \boldsymbol{\epsilon}_t\sim\Normal(0,\noisestd_i^2\eye_2),
    \end{equation}
    which is the command model of Sec.~\ref{ch5:sec:inference} clipped to the joystick range. Each operator then completes about three consecutive episodes from random start positions. An episode ends at a collision, at the goal, or at $\Tmax$. In total, the roll-outs contain $5\times10^6$ steps from 35,266 episodes \ctrack{1}{of} 11,756 synthetic operators.

    \subsubsection{Forward-Model Training}
    The four forward models requiring training (MLP, VAE, Trans, and VQ-BeT) were trained offline on these roll-outs. Episodes that end in a collision are kept along with those that reach the goal, since removing them would remove the riskiest behavior from the data. Every step $t$ whose window \eqref{ch5:eq:fm-window} lies within one episode gives an example $(\boldsymbol{\xi}_t,a_t)$; the command $a_t$ may end the episode. Each input feature is standardized with the mean and standard deviation of the training set, and the commands are not rescaled. Each model minimizes its loss from Sec.~\ref{ch5:sec:inference} with Adam \cite{kingma2015adam}, or AdamW \cite{loshchilov2019decoupled} for VQ-BeT, for 200 epochs of 1000 batches of 512 examples. Appendix~\ref{app:training} describes the examples, the preprocessing, and the training procedure in detail.

    \subsubsection{Test \ctrack{1}{Pipeline}}
    The examples are divided by whole episodes into five groups of equal size, so no step appears in two groups. Four groups form a 4-fold cross-validation, and the fifth is used only for the hyperparameter search (Appendix~\ref{app:hpo}). In each fold, one group is the test set, $5\times10^4$ examples of the other three form the validation set, and the rest form the training set. Each model keeps the epoch with the lowest validation \ac{MSE}. We report the test \ac{MSE} over both command dimensions as the mean $\pm$ standard deviation over the four folds, together with a baseline that always predicts the mean training command (Table~\ref{app:tab:fm-results}).
    In contrast, the Oracle, EUT, Bayes-LR-1H, and Bayes-LR need no training. They run online through the same held-out episodes: each method starts from its initial condition at the first step of an episode (i.e., as at the start of each human trial), predicts $a_t$ from $\obs_t$ and the commands before $t$, and then updates with $a_t$. All \numFM methods are scored on the same steps (i.e., the steps $t\ge\ndelay$ whose window \eqref{ch5:eq:fm-window} lies within the episode) of the 27,153 held-out episodes in the four folds. The target is the executed command \eqref{ch5:eq:synthetic-operator}, including its noise. Thus, the error of the Oracle measures the noise floor that no predictor can remove.

    \subsubsection{Algorithm Selection} 
    An algorithm is eligible for selection only if its mean per-step wall-clock time $c$ (time of expert forward pass $+$ $f_{\mathrm{pred}}$ $+$ $f_{\mathrm{upd}}$) is below the control period $\dt=100$~ms. This ensures that the \ctrack{1}{policy-mixing} algorithm can run in real time on the robotic hardware.
    For the mixing methods, $c$ includes the forward pass of all \nexp~experts, the update with $a_{t-1}$ and the prediction. For the learned forward models, it includes the standardization of the window and one forward pass. All methods are timed as deployed, on the same CPU (AMD Ryzen 7 3700X) with a batch size of one and eight threads, over about 2,000 steps after a warm-up.
    We report the mean $\bar{c}$, the standard deviation, and the 95th percentile $c_{95}$ over all timed steps.
    Among eligible algorithms, we select the one with the lowest action error.
    Action error is measured using the average L2 norm $\lVert a_t-\infer{a}_t\rVert_2$ along with the error in its steering (x) and velocity (y) command components, with every prediction clipped to $A=[-1,1]^2$.
    All errors are averaged over the scored steps of each held-out episode, so that each episode contributes one value, and are reported as the mean $\pm$ standard deviation across episodes.

    \subsection{Human Experiments}\label{ch5:sec:human-methods}

    \subsubsection{Study Design}\label{ch5:sec:study-design}
        The inference algorithm selected in simulation (Bayes-LR) is then deployed in the human experiments. Each participant's commands are delay-compensated by either an \ac{EUT} or an \ac{RSTOM} partner, and the primary outcomes are risk alignment and trust dynamics. Partner $\in$ \{\ac{EUT}, \ac{RSTOM}\} is a \ctrack{1}{between-subjects} factor assigned at the start of the experiment, and sex is a \ctrack{1}{between-subjects} factor. Layout and delay are within-subject factors presented in the same fixed order to every participant. \ac{BRP} ($M = 0.11$, $SD = 0.05$) and age are treated as covariates. However, because neither feature was significant, sex and age were excluded from the final analysis. The final model therefore included Partner, \ac{BRP}, and the Partner $\times$ \ac{BRP} interaction.
        Following the reasons stated in \cite{smith2026beyond}, we exclude \ac{RPS}\ctrack{1}{~\cite{meertens2008measuring}} from the analysis \ctrack{1}{because of} its low correlation with observed risk tendencies (see Sec.~\ref{ch5:sec:rs-results} for supporting results). Hypotheses H1--H8 were tested with a between-subjects analysis of covariance (ANCOVA). Each participant's score on each outcome was the mean over their nine assisted trials, so every participant contributed one observation per outcome. Partner was effect-coded (\ac{RSTOM} $= +1$, \ac{EUT} $= -1$), and effects were tested with Type~III sums of squares.
        The hypotheses in Sec.~\ref{ch5:sec:hypothesis} were directional, so $p$ values for the Partner effects (H1--H8) and the interactions (H1.1--H8.1) are one-sided in the predicted direction. 
         Given the small sample ($N=14$), significance is evaluated at $\alpha=.10$. 
          While this may inflate Type I errors (false positives), we judged $\alpha=.10$ to be sufficient because the cost of a Type II error (false negative) is greater%
                \footnote{All significance testing is framed as improvements of \ac{RSTOM} over \ac{EUT}. Therefore, a Type I error would only mean incorrectly reporting that \ac{RSTOM} did better than \ac{EUT} when it did not, not that \ac{EUT} did better than \ac{RSTOM}.
                Thus, a Type I \ctrack{1}{error} would likely not contain a case where implementing \ac{RSTOM} degrades interaction quality in reality.} 
            \ctrack{1}{in a setting where data collection is laborious and statistical power is limited}%
                \footnote{
                Every trial required either a reset of robot location or re-arrangement of the layout in a remote location. 
                The result is a rather lengthy and effortful experiment when attempting to 
                    detect the subtle effect size of risk-sensitivity on driving behaviors
                    in the presence of high system variance and noise.
                In other words, the distance to obstacles and speed (risk-preference), while important, \ctrack{1}{are} small in magnitude compared to differences in operator skill, familiarity with teleoperation, and noise from human stochasticity or errors. 
                }.

    \subsubsection{Procedure}
        Before the experiment, demographic data (age and sex) and the pre-trial \ac{RPS} measure are collected. Participants are then given a brief introduction to the task, controls, and procedure for the experiment. Each participant completes nine trials in a fixed order: the easy, medium, and hard layouts, each at one-way delays of $\delay\in\{0.1,0.3,0.5\}$~s. Before each trial, a participant practices the same layout $\times$ delay condition without any compensation to become familiar with it and to provide an experience to contrast against the \ctrack{1}{delay-compensation} mode\footnote{This practice run lets participants judge whether to rely on the agent for compensation, that is, whether they could perform better on their own.}. After each trial, the participant completes the trust survey used in our prior human studies \cite{smith2025wrong,smith2026beyond}. This survey additionally includes a two-item \ac{SRA} measure of the participant's risk perceptions of the agent.

    \subsubsection{Measures}
        The measures address four constructs: baseline human risk-sensitivity, performance, risk alignment, and trust. The definitions for these measures are as follows:

        Performance is defined in this task as ``as fast as possible while avoiding collision with obstacles.'' Therefore, we evaluate performance \ctrack{1}{by} task completion time (s) and \ctrack{1}{the} number of collisions. To prevent counting a single collision multiple times, the collision count is only indexed once the robot has moved at least \ctrack{1}{0.5~m} away from the previous collision.

        As in \cite{smith2026beyond}, the \ac{RPS} measure is deployed as a self-report measure of human risk-sensitivity. However, results from \cite{smith2026beyond} showed that a behavioral measure of risk has more ecological validity. Therefore, we deploy the \ac{BRP} measure in place of the \ac{ICRP} measure of \cite{smith2026beyond}. During the no-compensation practice run\footnote{Only computing this measure during no-compensation mode keeps the measure of risk-sensitivity independent of the study's partner manipulation.} for each trial, we measure the participant's \ac{BRP}, defined as $(1-d_{norm})\times|\vel|_{norm}$, where $d_{norm} \in [0,1]$ is the average distance to the closest obstacle and $|\vel|_{norm}$ $\in [0,1]$ is the average speed. Both variables are normalized by their maximum across participants within each layout $\times$ delay condition to obtain $BRP_{trial}$, which is averaged over trials within each participant to obtain \ac{BRP}. Thus, this \ctrack{1}{gives} a relative measure of behavioral risk-taking tendencies across all participants, similar to the \ac{ICRP} of \cite{smith2026beyond}.

        Two measures of risk alignment are deployed in the present study. First, action disagreement $\actagree$ is defined as the average L2 distance between the human command $a_t=(\asteer,\avel)$ and the partner's prediction $\infer{a}_t$, computed for each partner. This provides a measure of how \ctrack{1}{well aligned} the human and partner policies were during trials. Second, the \ac{SRA} measure is collected along with the trust survey after each trial. Participants rate two items in response to the prompt ``What percent of the time will the assistive controller be\ldots'': ``too risky'' (reverse coded) and ``too safe.'' An \ac{SRA}\ctrack{1}{~$>0$} implies that an agent needed to be more risk-seeking than it was, while \ac{SRA}\ctrack{1}{~$<0$} implies that it needed to be more risk-averse. 
        
        Similar to \cite{smith2026beyond}, we evaluate trust level, trust adjustment (\dtrust), negativity bias (\dtrustmag), and stabilization ($\Delta$\dtrustmag). We refer the reader to \cite{smith2026beyond} for definitions of these measures. The present study also allowed the operator to disable the assistive controller as a behavioral measure of reliance. However, this feature was generally not used, and we consequently exclude this measure from our results.

    \subsubsection{Hypotheses}\label{ch5:sec:hypothesis}

        Prior works \cite{smith2025risk,smith2025wrong} suggest that a partner whose risk-sensitivity is aligned with the human's improves both agreement with the human and trust in the partner. We expect the same benefits when \ac{RSTOM} predicts the operator's current command for delay compensation. We also expect these benefits to be larger for more risk-averse operators following trends in \cite{smith2026beyond}. Therefore, we propose the following hypotheses: \textit{relative to an \ac{EUT} partner, an \ac{RSTOM} partner will...}
            \begin{enumerate}
                \item[\namedlabel{ch5:h:time}{\textbf{H1}}:] complete the task faster. %
                \item[\namedlabel{ch5:h:collision}{\textbf{H2}}:] reduce the number of collisions.%
                \item[\namedlabel{ch5:h:actalign}{\textbf{H3}}:] achieve greater action agreement (i.e., lower action disagreement).%
                \item[\namedlabel{ch5:h:sra}{\textbf{H4}}:] achieve greater subjective risk alignment. %
                \item[\namedlabel{ch5:h:trust}{\textbf{H5}}:] achieve greater mean trust level.%
                \item[\namedlabel{ch5:h:dtrust}{\textbf{H6}}:] lead to more positive trust adjustment. %
                \item[\namedlabel{ch5:h:negativity}{\textbf{H7}}:] have \ctrack{1}{a} lower overall magnitude of trust adjustments.%
                \item[\namedlabel{ch5:h:stabilization}{\textbf{H8}}:] decrease \ctrack{1}{the} magnitude of trust adjustments more rapidly.%
        \end{enumerate}
        
        For \ctrack{1}{H1--H8}, we also assert sub-hypotheses H\#.1 that the mentioned effect and its directionality \ctrack{1}{are} more prominent with risk-averse participants. This follows from the asymmetric benefit found in \cite{smith2026beyond}.

    \section{Simulated Experiments}\label{ch5:sec:simulated-experiments}

\begin{figure}[t]
        \centering
       
        \includegraphics[width=0.99\linewidth]{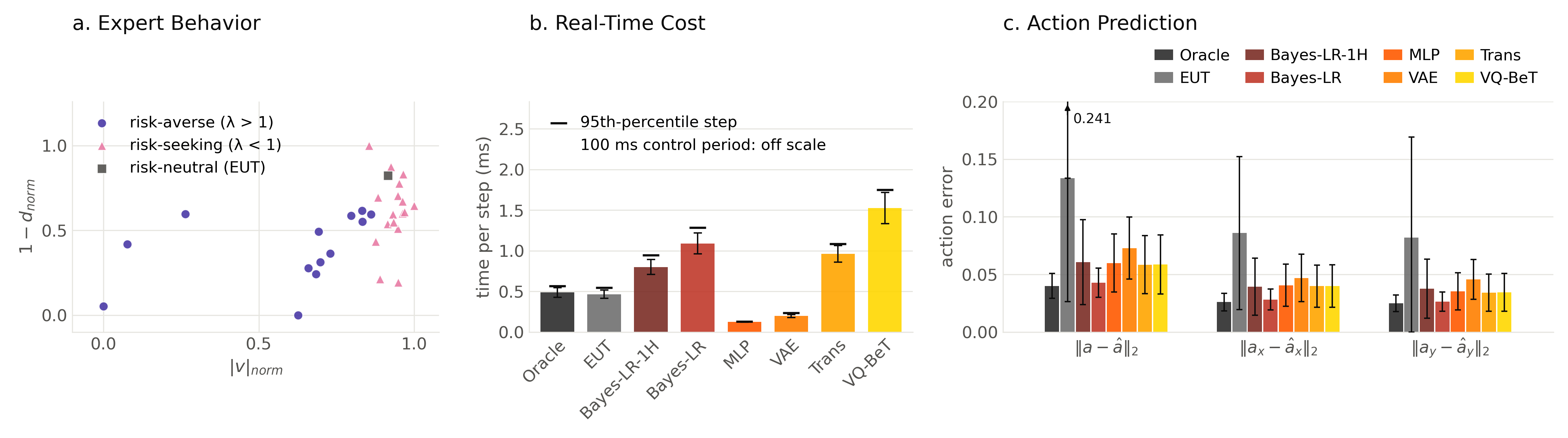}
       
        \caption[Simulation Results]{Simulated experiment results. 
            (a) shows the average speed against average distance to the nearest obstacle to characterize the risk-sensitivity of the experts.
            (b) shows wall-clock time spent per prediction against the 100~ms control period. 
            (c) shows the L2 error and its steering and velocity components between the predicted and executed commands. Bars show the mean and error bars $\pm1$ standard deviation across held-out episodes.}
        \Description{Three panels of simulation results. Panel (a) is a scatter plot of the expert policies, with normalized average speed on the horizontal axis and one minus the normalized average distance to the nearest obstacle on the vertical axis. Risk-averse experts (circles) span a wide range of speeds and clearances, risk-seeking experts (triangles) cluster at high speed and mostly small clearance, and the single risk-neutral EUT expert (square) lies among them. Panel (b) is a bar chart of the wall-clock time per prediction step for the eight methods: Oracle, EUT, Bayes-LR-1H, Bayes-LR, MLP, VAE, Trans and VQ-BeT. All bars lie below 2 ms, markers show the 95th-percentile step, and the 100 ms control period is off the scale. Panel (c) is a grouped bar chart of action error for the same eight methods, for the total error and its steering and velocity components. EUT has the largest error, Bayes-LR has the lowest error after the Oracle, and the other methods lie in between.}
        \label{ch5:fig:sim-results}
    \end{figure}

    Figure~\ref{ch5:fig:sim-results} summarizes the simulated experiments of Sec.~\ref{ch5:sec:analysis-sim}: (a) the behavior of the experts that the synthetic operators mix, 
    (b) the time each method needs per prediction, 
    and (c) how well each method predicts the operator's command.

    \paragraph{Expert Behavior.}
    Figure~\ref{ch5:fig:sim-results}(a) places each expert by its average speed and its average distance to the nearest obstacle during one deterministic roll-out from the default start, both min-max scaled over the experts shown. The \ac{CPT} parameters produce varied behavior in this space consistent with \ctrack{1}{risk-seeking (more upper-right points) and risk-averse (more lower-left points) behavior}. Notably, the risk-neutral expert lies further toward the upper right than some risk-seeking experts. This results from classifying the experts by the loss-aversion parameter $\lambda$ alone, whereas the full \ac{CPT} transformation is more complex \eg{depending on the prospects, probability transformations may generate more pessimism than the $\lambda$ parameter generates optimism}. 
    Thus, the library spans a range of risk-sensitive driving behaviors over which the forward model methods can interpolate.

    \paragraph{Real-Time Cost.}
    Figure~\ref{ch5:fig:sim-results}(b) shows the wall-clock time per prediction against the 100~ms control period. All methods easily stayed below the desired threshold with the following step times \ctrack{1}{(ms)} for 
    Oracle	$(M=	0.49	, \; SD=	0.06	$),
    EUT	$(M=	0.47	, \; SD=	0.05	$),
    Bayes-LR-1H	$(M=	0.80	, \; SD=	0.09	$),
    Bayes-LR	$(M=	1.09	, \; SD=	0.13	$),
    MLP	$(M=	0.12	, \; SD=	0.00	$),
    Transformer	$(M=	0.96	, \; SD=	0.10	$),
    VAE	$(M=	0.20	, \; SD=	0.02	$), and
    \ctrack{1}{VQ-BeT}	$(M=	1.53	, \; SD=	0.19	$)
    For the mixing methods, most of this time is the forward pass of the \nexp experts.

    \paragraph{Action Prediction.}
    Figure~\ref{ch5:fig:sim-results}(c) shows the error between each method's predicted command and the executed command. Because the target includes the operator's command noise, the error of the 
        Oracle marks the noise floor of $M = 0.04, SD=0.01$. 
        Bayes-LR reached    $M = 0.04,\; SD = 0.012$, 
        Bayes-LR-1H         $M = 0.06,\; SD = 0.04$, 
        and EUT             $M = 0.13,\; SD = 0.11$.
    The learned forward models reached 
            MLP             $M = 0.06, SD =  0.03$,
            VAE             $M = 0.07, SD =  0.03$,
            Transformer     $M = 0.06, SD =  0.03$,	
            and VQ-BeT     $M = 0.06, SD =  0.03$.

    \paragraph{Algorithm Selection.} \ctrack{1}{Because} all methods met the real-time computation requirement, the algorithm was selected \ctrack{1}{on accuracy alone}. 
    Bayes-LR was therefore selected and deployed in the human experiments of Sec.~\ref{ch5:sec:human-experiments}.

\section{Human Experiments}\label{ch5:sec:human-experiments}

    \subsection{Participants}
    \revii{Fourteen participants were recruited (ten male, four female; age $M=28.5$, $SD=2.51$), and seven were assigned to each partner. The experiment lasted approximately 45 minutes, and participants were compensated \$15 for their time. This study was approved by the Arizona State University Institutional Review Board (STUDY00022827).}    
    Significance testing for the following results can be found in Table~\ref{ch5:tab:stats}.
    No significant interaction effects with Partner were found for age, sex, layout, or delay.

      \begin{table}[!htp]\centering\small
        \setlength{\tabcolsep}{4pt}
        \caption[Significance Tests for the Human Experiments]{Significance Testing for Risky Teleoperation Experiments}\label{ch5:tab:stats}
        \begin{threeparttable}%
        \begin{tabular}{llcccccccc}\toprule
        & & & & & & &\multicolumn{2}{c}{Adjusted $M$ ($SD$)} \\\cmidrule{8-9}
        Hyp. &Outcome &df &MS &$F(1, 10)$ &sig$^\dagger$ &$\eta^2_p$ &EUT &\ac{RSTOM} \\\midrule\textbf{}
        {H1} &Trial Duration $\downarrow$ &1 &96.8 &1.62 &0.12 &0.14 &35.9 (8.50) &32.9 (8.33) \\
        \; \textit{H1.1} &\textit{... more so with risk-averse} &1 &78.1 &1.31 &0.86 &0.12 & & \\
        H2 &Collisions $\downarrow$ &1 &6e-3 &0.16 &0.35 &0.02 &0.33 (0.22) &0.27 (0.16) \\
        \; \textit{H2.1} &\textit{... more so with risk-averse} &1 &0.07 &1.78 &0.11 &0.15 & & \\
        \textbf{H3} &\textbf{Action disagreement $\downarrow$} &\textbf{1} &\textbf{0.01} &\textbf{2.88} &\textbf{0.06} &\textbf{0.22} &\textbf{0.39 (0.08)} &\textbf{0.34 (0.05)} \\
        \; \textit{H3.1} &\textit{... more so with risk-averse} &1 &7e-4 &0.14 &0.64 &0.01 & & \\
        \textbf{H4} &\textbf{Risk misalignment |SRA| $\downarrow$} &\textbf{1} &\textbf{0.14} &\textbf{2.51} &\textbf{0.07} &\textbf{0.20} &\textbf{0.40 (0.24)} &\textbf{0.18 (0.20)} \\
        \; \textit{H4.1} &\textit{... more so with risk-averse} &1 &0.02 &0.39 &0.27 &0.04 & & \\
        \textbf{H5} &\textbf{Trust level $\uparrow$} &\textbf{1} &\textbf{0.04} &\textbf{2.02} &\textbf{0.09} &\textbf{0.17} &\textbf{0.61 (0.14)} &\textbf{0.74 (0.11)} \\
        \; \textit{H5.1} &\textit{... more so with risk-averse} &1 &0.01 &0.79 &0.20 &0.07 & & \\
        \textbf{H6} &\textbf{Trust adjustment $\uparrow$} &\textbf{1} &\textbf{5e-3} &\textbf{4.50} &\textbf{0.03} &\textbf{0.31} &\textbf{-0.02 (0.02)} &\textbf{0.02 (0.04)} \\
        \; \textit{H6.1} &\textit{... more so with risk-averse} &1 &3e-5 &0.03 &0.57 &0.00 & & \\
        H7 &Adjustment magnitude $\downarrow$ &1 &5e-3 &1.10 &0.84 &0.10 &0.08 (0.03) &0.12 (0.08) \\
        \; \textit{H7.1} &\textit{... more so with risk-averse} &1 &6e-4 &0.13 &0.64 &0.01 & & \\
        H8 &Change in adj.\ magnitude $\downarrow$ &1 &4e-6 &0.02 &0.44 &0.00 &0.01 (0.01) &0.01 (0.02) \\
        \; \textit{H8.1} &\textit{... more so with risk-averse} &1 &9e-5 &0.46 &0.74 &0.04 & & \\
        \bottomrule
        \end{tabular}%
        \begin{tablenotes}[flushleft]\footnotesize
        \item[] \textit{Note.} $^\dagger$One-tailed $p$ value in the direction indicated by $\downarrow$/$\uparrow$, that is, whether the hypothesis predicts a lower or higher value for \ac{RSTOM} than for \ac{EUT}.
        \end{tablenotes}
        \end{threeparttable}
    \end{table}

    \subsection{Human Risk-Sensitivity Results}\label{ch5:sec:rs-results}
    As in \cite{smith2026beyond}, a Pearson correlation analysis showed a weak correlation between \ac{RPS} and \ac{BRP} ($r=0.20$).
    Results show that \ac{RPS} had a moderate correlation with $|\vel|_{norm}$ ($r=0.58$) but a very weak correlation with $d_{norm}$ ($r=0.11$).
    Conversely, \ac{BRP} correlated very weakly with $|\vel|_{norm}$ ($r=0.1$) and very strongly with $d_{norm}$ ($r=-0.8$).
    The only significant correlation found was between \ac{BRP} and $d_{norm}$ ($p=0.02$), suggesting that the variance between participants was far greater in $d_{norm}$, since \ac{BRP} is a product of normalized values. Consequently, $d_{norm}$ seems to be the dominant feature when discriminating risk-sensitive behaviors. We therefore treat \ac{BRP} as the more valid measure of human risk-sensitivity, consistent with the results of \cite{smith2026beyond} supporting the use of \ac{ICRP}. 
    Notably, \ac{BRP} in the current study is a relative, post-hoc measure between participants, which differs from the \ac{ICRP} measure of \cite{smith2026beyond}, which directly asked \ctrack{1}{for} preferences with clear risk-sensitive attributions. \ac{BRP} therefore supports only relative claims (``more averse'' or ``more seeking'') rather than the absolute classifications provided by \ac{ICRP}. \ctrack{1}{Accordingly}, we split participants into these two classes using the median \ac{BRP} value of \BRPmedian: a participant is ``more averse'' when \ac{BRP} $\leq$\BRPmedian \xspace and ``more seeking'' when \ac{BRP} $>$ \BRPmedian.

    \subsection{Performance Results}

      \revii{Results for the Partner main effect and Partner $\times$ \ac{BRP} interaction effect on trial duration can be found in Fig.~\ref{ch5:fig:results-performance}(a). 
      The ANCOVA revealed no significant main effect of Partner on trial duration, $F(1,10)=1.62$, $p=0.12$, $\eta^2_p=0.14$, although trials with the \ac{RSTOM} partner were shorter on average (difference $=-3.0$~s). 
      The Partner $\times$ \ac{BRP} interaction was not significant.
      }
    \revii{Results for the Partner main effect and Partner $\times$ \ac{BRP} interaction effect on the number of collisions can be found in Fig.~\ref{ch5:fig:results-performance}(b). Neither the Partner main effect, $F(1,10)=0.16$, $p=0.350$, $\eta^2_p=0.02$, nor the Partner $\times$ \ac{BRP} interaction, $F(1,10)=1.78$, $p=0.106$, $\eta^2_p=0.15$, was significant. 
    }

    \newcommand{\reswidth}{0.8\linewidth}
    
    \begin{figure}[ht]
        \centering
        \includegraphics[width=\reswidth]{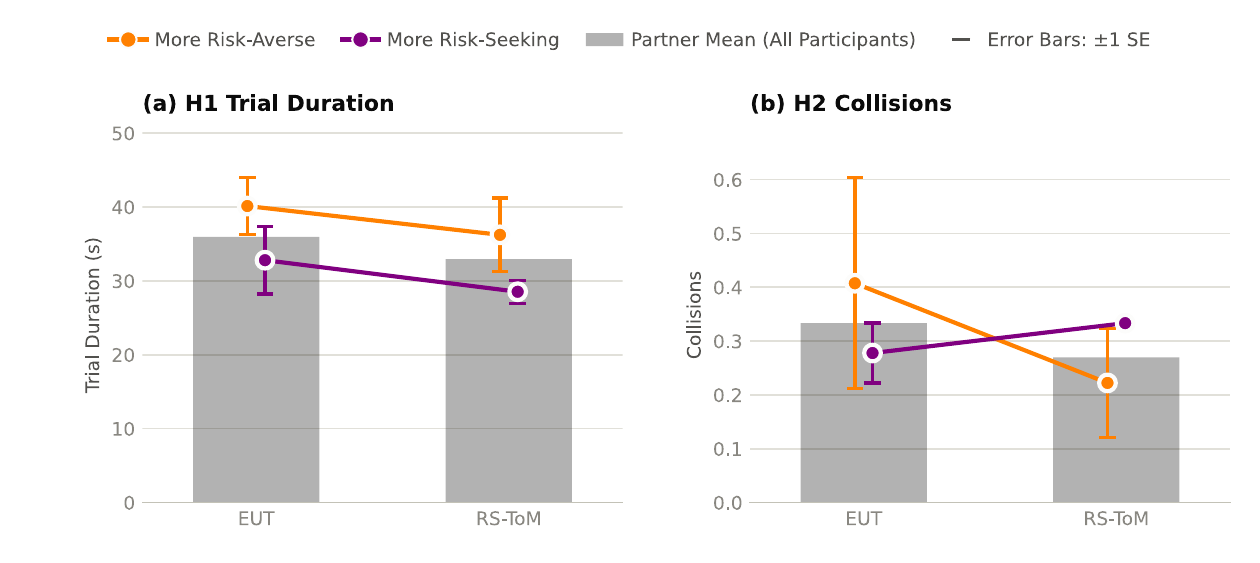}
        \caption[Performance Results]{Performance Results.
        (a) Shows the average task completion time.
        (b) Shows the average number of collisions. Bars show the grand mean for the partner main effect while lines indicate interaction between partner $\times$ \ac{BRP} classification.}
        \Description{Performance Results.
        (a) Shows the average task completion time.
        (b) Shows the average number of collisions. Bars show the grand mean for the partner main effect while lines indicate interaction between partner x BRP classification.}
        \label{ch5:fig:results-performance}
    \end{figure}

    \subsection{Risk Alignment Results}

\begin{figure}[h]
        \centering
        \includegraphics[width=\reswidth]{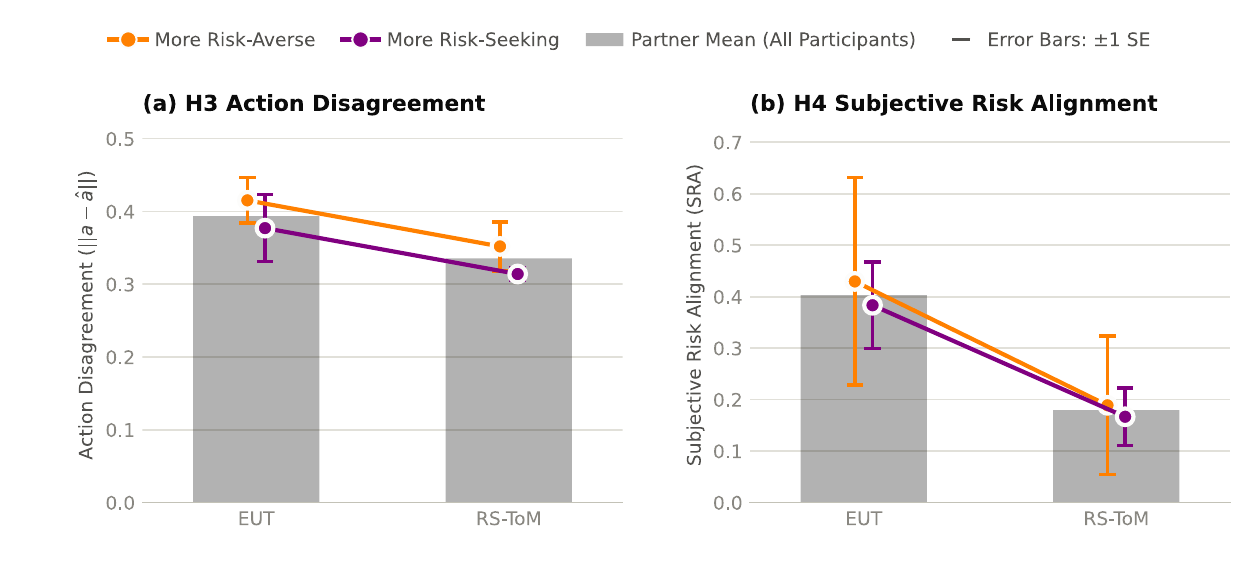}
        \caption[Human Risk Alignment Results]{Risk Alignment Results. (a) Shows the L2 norm action disagreement (lower = more agreement) between the predicted and true human action. (b) Shows the subjective risk alignment (SRA) (higher = less aligned). Bars show the grand mean for the partner main effect while lines indicate interaction between partner $\times$ \ac{BRP} classification. }
        \Description{Two panels comparing the EUT and RS-ToM partners. Gray bars show each partner's mean over all participants, and orange and purple lines show the means for more risk-averse and more risk-seeking participants, with error bars of plus or minus one standard error. Panel (a), for H3, shows action disagreement, which is lower with the RS-ToM partner (about 0.34) than with the EUT partner (about 0.39) in both participant groups. Panel (b), for H4, shows subjective risk misalignment, where higher means less aligned, which is lower with the RS-ToM partner (about 0.18) than with the EUT partner (about 0.40) in both participant groups.}
        \label{ch5:fig:results-alignment}
    \end{figure}

    \revii{Results for the Partner main effect and Partner $\times$ \ac{BRP} interaction effect on action disagreement can be found in Fig.~\ref{ch5:fig:results-alignment}(a). The ANCOVA showed a significant main effect of Partner on action disagreement, $F(1,10)=2.88$, $p=0.060$, $\eta^2_p=0.22$. 
    Action disagreement was lower for the \ac{RSTOM} partner ($M=0.34$, $SD=0.05$) than for the \ac{EUT} partner ($M=0.39$, $SD=0.08$). No significant interaction with human risk-sensitivity was observed ($F(1,10)=0.14$, $p=0.640$).
    }

    \revii{Results for the Partner main effect and Partner $\times$ \ac{BRP} interaction effect on subjective risk misalignment ($|$\ac{SRA}$|$) can be found in Fig.~\ref{ch5:fig:results-alignment}(b). The ANCOVA showed a significant main effect of Partner, $F(1,10)=2.51$, $p=0.072$, $\eta^2_p=0.20$. Participants perceived less risk misalignment with the \ac{RSTOM} partner ($M=0.18$, $SD=0.20$) than with the \ac{EUT} partner ($M=0.40$, $SD=0.24$). 
    The Partner $\times$ \ac{BRP} interaction was not significant ($F(1,10)=0.39$, $p=0.272$).
    }

    \subsection{Trust Results}

      \begin{figure}[t]
            \centering
            \includegraphics[width=\reswidth]{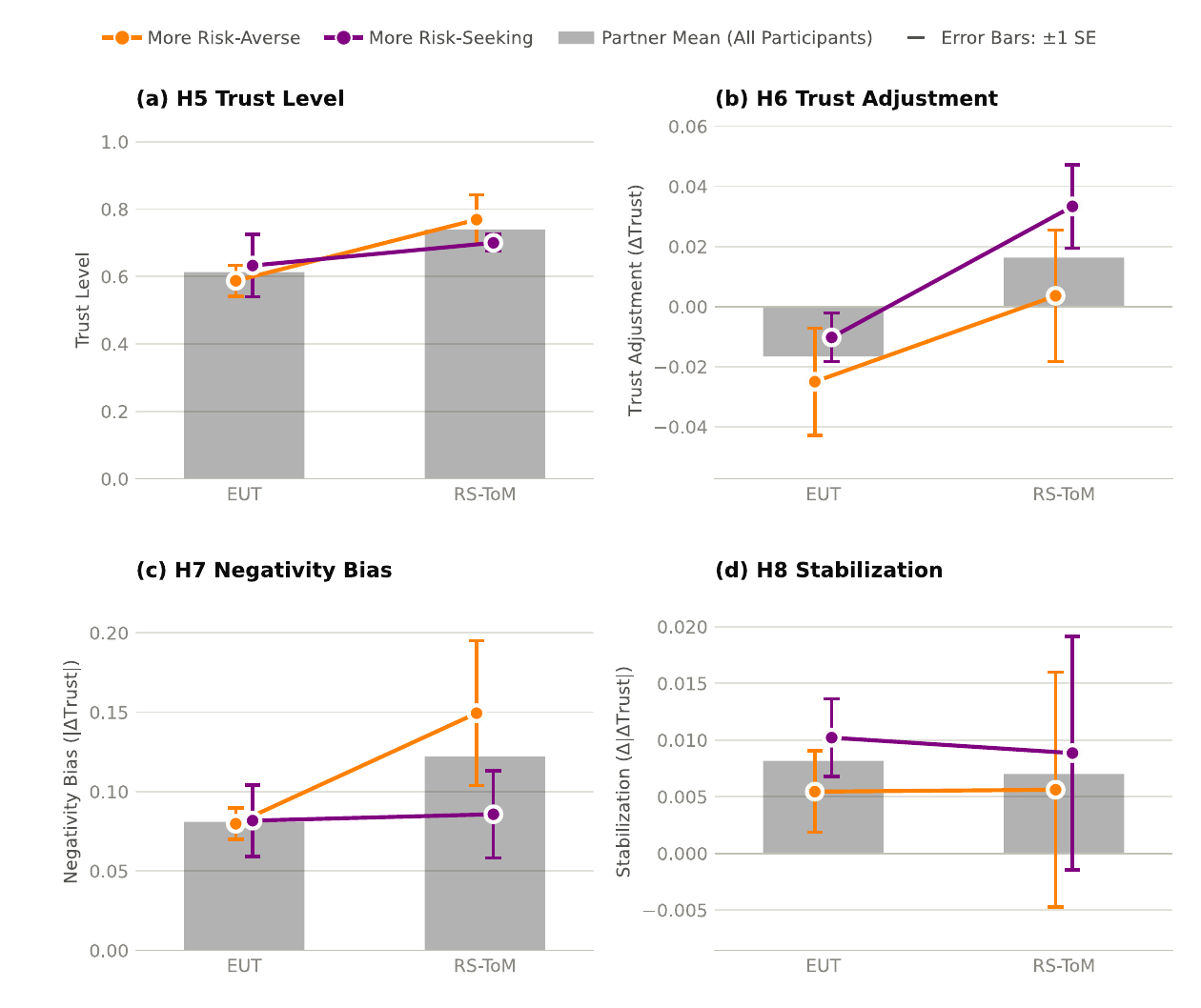}
            \caption[Human Trust (Dynamics) Results]{Trust (Dynamics) Results.
            (a) Shows the mean trust level scores from the post-trial survey,
            (b) shows the trust adjustment (\dtrust) between trials,
            (c) shows the trust negativity bias measure (magnitude of trust adjustments \dtrustmag),
            and (d) shows the trust stabilization measure (change in trust adjustment magnitude $\Delta$\dtrustmag).
            Bars show the grand mean for the partner main effect while lines indicate interaction between partner $\times$ \ac{BRP} classification.
            }
            \Description{Four panels comparing the EUT and RS-ToM partners, with gray bars for each partner's mean over all participants and orange and purple lines for more risk-averse and more risk-seeking participants, with error bars of plus or minus one standard error. Panel (a), for H5, shows trust level, which is higher with the RS-ToM partner (about 0.74) than with the EUT partner (about 0.61). Panel (b), for H6, shows the trust adjustment between trials, which is negative with the EUT partner and positive with the RS-ToM partner in both participant groups. Panel (c), for H7, shows the magnitude of trust adjustments (negativity bias), which is similar between partners for more risk-seeking participants and higher with the RS-ToM partner for more risk-averse participants, with large error bars. Panel (d), for H8, shows the change in adjustment magnitude (stabilization), which stays near zero for both partners with overlapping error bars.}
            \label{ch5:fig:results-trust}
    \end{figure}

    \revii{Results for the Partner main effect and Partner $\times$ \ac{BRP} interaction effect on trust level can be found in Fig.~\ref{ch5:fig:results-trust}(a). The ANCOVA showed a significant main effect of Partner on trust level, $F(1,10)=2.02$, $p=0.093$, $\eta^2_p=0.17$. Mean trust level was higher for the \ac{RSTOM} partner ($M=0.74$, $SD=0.11$) than for the \ac{EUT} partner ($M=0.61$, $SD=0.14$). 
    The Partner $\times$ \ac{BRP} interaction was not significant ($F(1,10)=0.79$, $p=0.197$). 
    }

     \revii{Results for the Partner main effect and Partner $\times$ \ac{BRP} interaction effect on trust adjustment can be found in Fig.~\ref{ch5:fig:results-trust}(b). The ANCOVA showed a significant main effect of Partner on trust adjustment, $F(1,10)=4.50$, $p=0.030$, $\eta^2_p=0.31$, the largest effect among the outcomes. Trust increased across trials with the \ac{RSTOM} partner ($M=0.016$, $SD=0.037$) but decreased with the \ac{EUT} partner ($M=-0.017$, $SD=0.023$). No significant interaction with human risk-sensitivity was observed ($F(1,10)=0.03$, $p=0.566$).}

    No significant effects were observed for negativity bias and stabilization. Although \ctrack{1}{Figs.~\ref{ch5:fig:results-trust}(c) and (d)} suggest main and interaction effects, high variability ($SD=0.06$ and $SD=0.02$, respectively) prevented them from reaching significance.

\section{Discussion}\label{ch5:sec:discussion}
This study examined whether \ac{RSTOM}, extended to continuous state and action spaces, can compensate for the delay on a teleoperator's commands in a way that aligns with their risk preferences. In contrast to our prior work \cite{smith2025wrong,smith2025risk,smith2026beyond}, which modeled the human as approximating a single policy within a discrete set of candidates, the present study models the human as lying within a continuous space spanned by the candidates. The human's policy is recovered with an inferred weight vector that linearly mixes discrete candidates to predict an action of a policy not contained within the original candidate set.
      In simulation, Bayes-LR recovered the actions of unseen agents most accurately while meeting the real-time requirement, and it was therefore deployed. \revii{With human operators, the \ac{RSTOM} partner achieved lower action disagreement (\ref{ch5:h:actalign}), less subjective risk misalignment (\ref{ch5:h:sra}), higher trust (\ref{ch5:h:trust}), and more positive trust adjustment (\ref{ch5:h:dtrust}) than the \ac{EUT} partner. These effects were medium to large ($\eta^2_p=0.17$--$0.31$) and significant at the one-sided $\alpha=.10$ level. The \ac{RSTOM} partner did not significantly change trial duration (\ref{ch5:h:time}), collisions (\ref{ch5:h:collision}), stabilization (\ref{ch5:h:stabilization}), or the magnitude of trust adjustments (\ref{ch5:h:negativity}). No Partner effect was significantly moderated by human risk-sensitivity (H1.1--H8.1).}

    \paragraph{Inference for Continuous RS-ToM.}
    The simulated experiments indicate that a closed-form posterior over mixing weights is sufficient to infer a risk-sensitive operator model online. Bayes-LR had the lowest action error of all methods other than the Oracle, at negligible additional time cost. This suggests that, given a pretrained policy population, explicit Bayesian inference generalizes to unseen mixtures more reliably than a than forward models learned from synthetic agents. The one-hot methods (EUT, Bayes-LR-1H) performed poorly because they cannot represent a blend of experts, so their error reflects the model class rather than the estimator. This motivates representing an operator as a convex combination over the \ctrack{1}{\ac{CPT}} policy space rather than as a single point within it.

    \paragraph{Measuring Human Risk-Sensitivity.}
    \ac{RPS} and \ac{BRP} were only weakly correlated ($r=0.20$) and appear to capture different aspects of behavior: \ac{RPS} correlated moderately with speed, whereas \ac{BRP} was dominated by obstacle clearance. One interpretation is that self-reported risk-taking corresponds to how fast operators intend to drive, while differences in actual behavior arise mainly in how closely operators pass obstacles. Consistent with \cite{smith2026beyond}, where the behavioral \ac{ICRP} was more valid than \ac{RPS}, this supports using a behavioral measure of risk-sensitivity. However, \ac{BRP} is normalized across participants within each layout $\times$ delay trial and therefore provides only a relative measure of risk-sensitivity. It supports claims that a participant is more averse or more seeking than others, but not that they are risk-averse or risk-seeking in absolute terms. The observed range was also narrow ($SD=0.050$). Computing \ac{BRP} only during uncompensated practice trials keeps it independent of the partner manipulation. Future work would nonetheless benefit from an absolute behavioral measure, ideally one expressed in the \ctrack{1}{\ac{CPT}} parameter space.

    \paragraph{Performance.}
    \revii{The \ac{RSTOM} partner did not significantly improve performance (\ref{ch5:h:time}, \ref{ch5:h:collision}).
    The pattern across risk-sensitivity is nonetheless suggestive. The reduction in collisions appeared only among more risk-averse operators, in the direction predicted by H2.1, whereas the reduction in trial duration appeared only among more risk-seeking operators, opposite to H1.1. Neither interaction was significant, so this pattern is best treated as a hypothesis for future work. If it holds, a risk-aligned partner would improve the dimension of performance that each operator prioritizes: safety for more risk-averse operators and speed for more risk-seeking operators. If found to be true, the asymmetric benefit for risk-averse participants found in \cite{smith2026beyond} would be reproduced here for collisions but not for completion time. 
    Because trust and alignment improved while overall performance did not, the trust gains are more plausibly explained by process-level constructs, namely how closely the partner's actions matched the operator's, than by task outcomes. This is consistent with the findings of \cite{smith2026beyond}.}

    \paragraph{Risk Alignment.}
    \revii{The \ac{RSTOM} partner predicted operators' commands more accurately than the \ac{EUT} partner (\ref{ch5:h:actalign}), and operators perceived it as less misaligned with their own risk-taking (\ref{ch5:h:sra}). This suggests that human teleoperation behavior is better approximated within the span of risk-sensitive policies than by a single risk-neutral policy, and that operators can perceive this difference.}

    Two caveats qualify this result. First, the \ac{RSTOM} agent adapts its weights online, whereas the \ctrack{1}{\ac{EUT}} agent is a fixed policy, so part of the improvement may stem from adaptivity rather than risk-sensitivity per se.
    An online-adapted \ctrack{1}{\ac{EUT}} baseline would separate these effects.
    Second, absolute disagreement on hardware remained much larger than action error in simulation.
    Three differences may account for this gap:
        real operators are noisy and need not lie within the convex hull of the population;
        the hardware observation is reconstructed from the \ctrack{1}{\ac{SLAM}} map and motion capture;
        and predictions re-enter the action history through the fused command.

    \revii{Neither alignment effect depended significantly on \ac{BRP} (H3.1, H4.1). Action disagreement decreased by a similar amount for more risk-averse and more risk-seeking operators, whereas the reduction in subjective misalignment was concentrated among more risk-averse operators. 
    The narrow \ac{BRP} range and small sample limit the power of these interaction tests. 
    }

    \paragraph{Trust (Dynamics).}
    \revii{Participants assisted by the \ac{RSTOM} partner reported higher trust (\ref{ch5:h:trust}). Their trust also increased across trials, whereas it decreased with the \ac{EUT} partner (\ref{ch5:h:dtrust}), and this was the largest effect observed ($\eta^2_p=0.31$). Together with \ref{ch5:h:actalign} and \ref{ch5:h:sra}, this is consistent with the relationship between alignment and trust observed in \cite{smith2026beyond}, although a mediating role of risk alignment cannot be tested with $N=14$. As with subjective misalignment, the gain in trust level was concentrated among more risk-averse operators, in the direction predicted by H5.1, but the interaction was not significant.}
    \revii{Contrary to \ref{ch5:h:negativity}, the magnitude of trust adjustments tended to be larger, not smaller, with the \ac{RSTOM} partner, and no effect was observed for stabilization (\ref{ch5:h:stabilization}). One possibility is that operators updated trust more strongly, in both directions, with a partner whose behavior they perceived as aligned; the present data cannot distinguish this from noise. With nine trials in a fixed order, these measures are also confounded with increasing layout difficulty and delay, and their variance was high.}
    Detecting changes in trust dynamics likely requires more trials per participant in a \ctrack{1}{between-subjects} design.
    Because arbitration is capped and scaled by predictor confidence and operator activity, assistance may have been subtle enough or helpful enough with both partners that disabling it was seldom considered.

    \subsection{\ctrack{1}{Limitations}}
        \paragraph{Methodological Limitations.} \label{sec:method-lims}
        The human study was of modest size ($N=14$, seven per partner, four female) and \ctrack{1}{used} a significance level of $\alpha=.10$ (see Sec.~\ref{ch5:sec:study-design} for justification). 
        While there may be ways to increase power, controlling system variance is challenging when participants are allowed to follow their natural risk behaviors, and larger samples are difficult to collect given the aforementioned cost of the experiment.
        Therefore, we recommend smaller, more focused studies to examine any single effect found significant here more closely.
        Additionally, layout and delay were presented in a fixed order, which confounds learning, fatigue, and task difficulty when studying trust dynamics. However, these effects on trust were of little interest in relation to the added cost of randomizing trial order\footnote{\ctrack{1}{To} randomize trial order, the layout would likely have to be re-arranged and a new delay set after every trial. This would add considerable time and effort costs that would need to be reflected in participant compensation.}.  

        \paragraph{Model Assumptions.}  The human model also makes three assumptions that may limit validity:
            i) the model assumes that operators compensate for observation delay but not action delay (see human model assumptions in Sec.~\ref{ch5:sec:risky-teleop-task}),
            ii) the dynamics belief is assumed rather than elicited or learned from operators\ctrack{1}{, which we believe to be of minimal consequence}%
                \footnote{The dynamics belief is simply a means to generate a belief distribution over the current state, which is then modified by \ctrack{1}{the \ac{CPT}} probability transformation. Thus, perceived probabilities of current state prospects are non-unique (e.g., sparse probability distributions can be recovered from dense dynamics beliefs given sufficiently low $\deltap$ and $\deltam$).},
            and iii) the inference algorithm was selected using mixtures of synthetic agents, and selection on human data may yield different results.

        \paragraph{Risk-Sensitivity Measurement.} \ctrack{1}{The} behavioral measure of ground-truth risk-sensitivity (\ac{BRP}) provides only relative comparisons between participants. Also, this measure provides risk-sensitivity only within the context of this task and does not directly translate to different domains. Thus, the labels ``more averse'' and ``more seeking'' describe behavior in this task relative to other participants and should not be read as optimism or pessimism at a broader scale.        
        However, we believe \ac{BRP} to be the best available measure \ctrack{1}{because} self-reported measures may not be good predictors of risky behavior \cite{smith2026beyond}.  
        
        \paragraph{Alternate Suboptimality Descriptions.} Finally, the candidate policies were generated from \ac{CPT} alone, so behavior caused by other biases (e.g., a limited planning horizon) may be attributed to risk-sensitivity. In this task, limited skill with the controls or misjudging the delay could also change speed and clearance to obstacles, which is the same behavioral signature that the \ac{CPT} candidates use to express risk attitude. Thus, part of what the \ac{RSTOM} partner aligned with may not be risk-sensitivity. Future work may separate these explanations by adding candidate policies generated from alternative models of suboptimality and testing whether the inferred weights still favor the \ac{CPT} candidates.

\section{Conclusion}\label{ch5:sec:conclusion}
Standard approaches to delay compensation model the operator as (noisy-)rational or learn their behavior from substantial prior data, and thus act on the operator's behalf without regard for their risk preferences. To address this, our work extends \ac{RSTOM} to continuous, delayed teleoperation: a population of \ac{CPT}-\ac{SAC} policies spans a continuous spectrum of risk-sensitive behavior, online inference places the operator within this space to predict their current command, and confidence-gated shared control fuses this prediction with the delayed command. In simulation, all inference methods met the real-time requirement, and Bayes-LR predicted the commands of synthetic operators most accurately. In a human study with 14 participants, an \ac{RSTOM} partner agreed more closely with operators' commands, was perceived as more aligned with their risk-taking, and earned higher trust that grew over trials when compared to an \ac{EUT} partner. Meanwhile, task performance did not change significantly, which suggests that aligning delay compensation with an operator's risk \ctrack{1}{attitude} is primarily a process-level route to improved trust.
Future work may test whether these results hold or change with larger sample sizes, in other teleoperation domains, and against alternative descriptions of human suboptimality. 
Overall, these findings suggest that a robot endowed with an \ac{RSTOM} would likely be a more trusted partner in risky, delayed teleoperation.

\begin{acks}
    This work was supported by the Air Force Office of Scientific Research under Award No. FA9550-23-1-0283.
    The authors used Claude (Anthropic), a generative AI tool, to help draft and copy edit portions of the manuscript text and to check citations against their sources. The authors reviewed, edited, and verified all AI-assisted content and take full responsibility for the work.
\end{acks}

\bibliographystyle{ACM-Reference-Format}
\bibliography{references}

\appendix
\section{Appendix}

\section{Forward-Model Training and Testing}\label{app:training}
    This appendix adds detail to the training and testing of the forward models in Sec.~\ref{ch5:sec:analysis-sim}.

    \paragraph{Examples.} The roll-outs are stored as one table of steps $(\obs_t,a_t,d_t)$, where $d_t$ marks the last step of an episode, and the examples are cut from this table. A window lies within one episode when no episode ends in steps $t-L,\dots,t-1$, so it never joins two episodes. Episodes that end in a collision are kept because the policies differ most in how they act close to failure. A model trained only on episodes that reach the goal would mostly see routine driving toward the goal and would miss the commands that separate cautious from aggressive policies. \ctrack{1}{Each recorded command is the synthetic operator's noisy, clipped blend of expert commands \eqref{ch5:eq:synthetic-operator}, so even an exact model of the operators would not reach zero \ac{MSE}.}

    \paragraph{Inputs.} The tokens of the Transformer and VQ-BeT lie in $\R^{32}$: the 30 observation features and the 2 command components, with the command of the last token set to zero. The standardization statistics come from the training set of each fold, without its validation windows. Standardized features are clipped to $\pm10$ standard deviations, and the zero command of the last token stays zero. The commands already lie in $[-1,1]^2$ and are not rescaled, so the \ac{MSE} is in the units of the command.

    \paragraph{Episode groups.} The episodes are visited in a random order, and each is added to the group that holds the fewest windows at that point. The groups are then cut to the size of the smallest by random subsampling. This leaves $958{,}185$ windows in each group, $4.79\times10^6$ in total, and $2{,}824{,}555$ training windows in each fold. The validation windows come from the same episodes as the training windows, so validation scores are slightly optimistic; they are used only to select the epoch. \ctrack{1}{The groups are split by episode rather than by synthetic operator, and every synthetic operator mixes experts from the same library, so the same experts appear in both training and test episodes. The test \ac{MSE} therefore measures prediction on new episodes rather than on new experts.}

    \paragraph{Optimization.} Every epoch draws its 1000 batches uniformly with replacement from the training windows, and no learning-rate schedule is used. After every epoch the validation \ac{MSE} is computed, and the weights of the epoch with the lowest value are kept. For VQ-BeT this is the \ac{MSE} of the decoded command \eqref{ch5:eq:fm-vqbet}, so every model is selected by the same measure. Before its Transformer trains, the VQ-BeT autoencoder is fitted to the commands of the training set with Adam, an $L_1$ reconstruction loss and a commitment loss, and its codebooks follow a moving average of the latents assigned to them (Table~\ref{app:tab:hpo-vqbet}). Table~\ref{app:tab:hpo-fixed} lists the remaining settings.

    \paragraph{Scoring.} The test \ac{MSE} averages the squared error over all test windows and both command components, and the mean absolute error (MAE) in Table~\ref{app:tab:fm-results} averages the absolute error in the same way. The spread over folds is the population standard deviation of the four fold scores. The mean-command baseline predicts the mean command of the fold's training set and reaches a test \ac{MSE} of $0.093$ to $0.095$ across folds.

\section{Hyperparameter Optimization}\label{app:hpo}
    The forward models are tuned by random search \cite{bergstra2012random} on the tuning group of Sec.~\ref{ch5:sec:analysis-sim}, which no cross-validation fold uses, so a selected configuration is never scored on test data. Within the tuning group, $5\times10^4$ windows form the validation set and the rest form the training set. VQ-BeT has a codebook and loss weights that the other models do not have, so it is searched separately with 40 configurations. Each configuration trains for 50 epochs of 1000 batches of 512 windows, and the configuration with the lowest validation \ac{MSE} of the decoded command is selected. Continuous hyperparameters are sampled uniformly or, for learning rates and loss weights, log-uniformly. Four configurations, all with learning rates above $10^{-3}$, diverged to the error of the mean predictor, and the ten best configurations lie within 2\% of each other in validation \ac{MSE}. The MLP, Transformer and VAE use fixed configurations from a preliminary search. Table~\ref{app:tab:hpo-vqbet} lists the VQ-BeT search space and selection, Table~\ref{app:tab:hpo-fixed} the configurations of the other models, and Table~\ref{app:tab:fm-results} the cross-validation results of all four.

    \begin{table}[h]
        \centering
        \caption[VQ-BeT Hyperparameter Search]{VQ-BeT search space and selected configuration. Ranges marked log are sampled log-uniformly.}
        \label{app:tab:hpo-vqbet}
        \begin{tabular}{lll}
            \toprule
            Hyperparameter & Searched & Selected \\
            \midrule
            Model width $d_{\mathrm{model}}$ & $\{64,96,128,192,256\}$ & 128 \\
            Attention heads & $\{4,8\}$ & 4 \\
            Transformer layers & $\{2,3,4,6\}$ & 3 \\
            Head hidden layers & $\{(128),(256,256),(512,512),(512,512,512)\}$ & $(512,512,512)$ \\
            Dropout & $[0,0.3]$ & 0.165 \\
            Learning rate & $[3\times10^{-5},3\times10^{-3}]$, log & $1.53\times10^{-4}$ \\
            Codebook size $C$ & $\{8,16,32,64\}$ & 32 \\
            Autoencoder latent size & $\{32,64,128,256,512\}$ & 256 \\
            Autoencoder training steps & $\{10^4,2\times10^4,4\times10^4\}$ & $10^4$ \\
            Focal parameter $\gamma_f$ & $[0,3]$ & 0.85 \\
            Weight of first-code loss & $[0.5,10]$, log & 7.57 \\
            Weight of second-code loss & $[0.1,2]$, log & 1.15 \\
            Weight of $L_1$ command loss & $[10^2,10^5]$, log & 184 \\
            \bottomrule
        \end{tabular}
    \end{table}

    \begin{table}[h]
        \centering
        \caption[Forward-Model Configurations]{Configurations of the MLP, Transformer and VAE, fixed from a preliminary search, and the settings shared by all forward models.}
        \label{app:tab:hpo-fixed}
        \begin{tabular}{lp{0.78\linewidth}}
            \toprule
            Model & Configuration \\
            \midrule
            MLP & 2 hidden layers of 256, dropout 0.05, Adam, learning rate $1.36\times10^{-4}$ \\
            Transformer & $d_{\mathrm{model}}=96$, 8 heads, 3 layers, dropout 0.05, Adam, learning rate $2.22\times10^{-4}$, gradient norm clipped at 1 \\
            VAE & encoder and decoder with 2 hidden layers of 256, latent size 32, $\beta_{\mathrm{KL}}=0.01$, Adam, learning rate $5.93\times10^{-4}$ \\
            VQ-BeT & AdamW with weight decay 0.1; autoencoder with 2 hidden layers of 128, commitment weight 5, codebook moving-average decay 0.8 \\
            All & batch 512, 200 epochs of 1000 batches, epoch with the lowest validation \ac{MSE}, seed 42 \\
            \bottomrule
        \end{tabular}
    \end{table}

    \begin{table}[h]
        \centering
        \caption[Forward-Model Cross-Validation Results]{Cross-validation results of the forward models with $L=\Delta L=\ndelay=6$. \ac{MSE} values are $\times10^{-3}$, mean $\pm$ standard deviation over the 4 folds. Time is training time per fold on one NVIDIA A100 GPU.}
        \label{app:tab:fm-results}
        \begin{tabular}{lrrrrr}
            \toprule
            Model & Parameters & Validation \ac{MSE} & Test \ac{MSE} & Test MAE & Minutes \\
            \midrule
            Transformer & 339k & 1.995 & $2.045\pm0.024$ & 0.0333 & 36 \\
            VQ-BeT & 1.98M & 2.026 & $2.071\pm0.022$ & 0.0334 & 44 \\
            MLP & 82k & 2.118 & $2.151\pm0.026$ & 0.0342 & 6 \\
            VAE & 173k & 3.177 & $3.211\pm0.189$ & 0.0426 & 11 \\
            Mean command & -- & -- & $93.7\pm0.9$ & -- & -- \\
            \bottomrule
        \end{tabular}
    \end{table}

\end{document}